\documentclass{midl} 

\usepackage{xcolor}
\usepackage{xurl}
\usepackage{longtable}
\usepackage{booktabs}
\usepackage{array}
\usepackage{multirow}

\usepackage{mwe} 
\jmlrvolume{-- Under Review}
\jmlryear{2027}
\jmlrworkshop{Full Paper -- MIDL 2027 submission}
\editors{Under Review for MIDL 2027}
\newcommand{\eatme}[1]{}

\title[Auditing Scanner Effects in Multimodal MRI]{Auditing Scanner Effects in Multimodal MRI-Based Cognitive Prediction in Parkinson’s Disease}

\midlauthor{\Name{Jagan Mohan Reddy Dwarampudi\nametag{$^{1}$}} \orcid{0009-0006-2947-4164} \Email{jdwaramp@CougarNet.uh.edu}\\
\addr $^{1}$ Department of Electrical and Computer Engineering, University of Houston, Houston, TX 77204
\AND
\Name{Karthik Reddy Mettu\nametag{$^{2}$}} \Email{karthikrm202002@gmail.com}\\
\addr $^{2}$ Independent Researcher
\AND
\Name{Md Mostafijur Rahman\nametag{$^{3}$}} 
\Email{mostafijur.rahman@ttu.edu}\\
\addr $^{3}$ Department of Electrical and Computer Engineering, Texas Tech University, Lubbock, TX 79409
\AND
\Name{Tania Banerjee\nametag{$^{1,4}$}} \Email{tbanerjee@uh.edu}\\
\addr $^{4}$ Department of Information Science Technology, University of Houston, Sugar Land, TX 77479
}

\begin{document}

\maketitle

\begin{abstract}
We investigated whether structural MRI improves
estimates of baseline cognitive performance beyond
clinical measures in Parkinson's disease, where
differences in acquisition and patient populations
may confound predictive gains.
Using data from 1,158 participants, we evaluated
210 non-cognitive clinical predictors, regional brain
volumes, fractal dimensions, and representations
from five pretrained MRI encoders.
We addressed three questions:
(1) Does MRI improve prediction beyond clinical
measures across seen and unseen scanner groups?
(2) Does reduced scanner predictability reflect
scanner-information suppression or reduced reliance
on MRI?
(3) How do adversarial learning and checkpoint-selection
constraints affect predictive performance?
For (1), clinical-only prediction achieved $R^2=0.090$.
Adding MRI through late fusion yielded an uncertain
gain ($\Delta R^2=0.012$, 95\% CI $[-0.003,0.028]$),
whereas adding scanner indicators yielded a supported
gain ($\Delta R^2=0.013$, 95\% CI $[0.006,0.020]$).
On unseen scanner groups, late fusion underperformed
clinical-only prediction
($\Delta R^2=-0.039$, 95\% CI $[-0.067,-0.013]$).
For (2), MedGemma features identified scanner groups
with 97.8\% balanced accuracy (chance, 16.7\%).
After CovBat, MedicalNet retained 69.0\% nonlinear
scanner predictability despite near-chance linear
performance. Adversarial training reduced fused
scanner predictability (56.6\% to 26.9\%) but
increased imaging scanner predictability
(63.1\% to 68.1\%).
For (3), adversarial training reduced $R^2$ from
0.089 to $-0.144$, with checkpoint-selection
constraints alone numerically reproducing 77\%
of this loss. Unlike checkpoint-selection constraints, adversarial
training reduced prediction sensitivity to MRI
removal (mean absolute prediction change:
0.141 to 0.058).
Training-time masking yielded descriptive improvements
under missing MRI representations.
Our study provides a controlled evaluation framework
for auditing incremental MRI utility, scanner
predictability, and model reliance on MRI, highlighting
the importance of acquisition-group holdout and matched
checkpoint-selection protocols in multimodal learning.
\end{abstract}


\section{Introduction}
\label{sec:introduction}

Cognitive impairment is a major non-motor manifestation
of Parkinson's disease (PD), with considerable
variability across patients \citep{weintraub2026cognition}.
Although clinical assessments, dopaminergic imaging,
and biological biomarkers have demonstrated predictive
utility \citep{schrag2017clinical,harvey2022prediction}, estimating
individual cognitive performance remains challenging.
Structural MRI provides complementary anatomical
information through regional volumes, patterns of
neurodegeneration, and anatomical complexity
\citep{caspell2017multimodal,zeighami2019prognostic}.
Pretrained MRI foundation models further offer learned
representations beyond predefined anatomical measurements
\citep{brainiac2026}.
However, whether these MRI representations improve
cognitive prediction beyond comprehensive clinical
measures remains unclear.

Establishing the additional predictive value of MRI
is challenging because imaging representations capture
both biological and acquisition-associated information
\citep{fortin2018harmonization,crossscanner2026,tao2026batch}.
Associations between acquisition characteristics,
patient populations, and cognitive outcomes may create
predictive shortcuts that limit generalization
\citep{geirhos2020shortcut,degrave2021shortcuts}.
Statistical harmonization aims to reduce systematic
acquisition-associated differences in imaging features
while preserving biological variation of interest
\citep{fortin2018harmonization}.
Domain-adversarial learning aims to suppress
acquisition-associated information within learned
representations
\citep{ganin2016domain,dinsdale2021unlearning}.
However, reducing such information does not necessarily
improve prediction \citep{zhao2019invariant}.
In multimodal models, reduced scanner predictability
in fused representations may reflect reduced reliance
on MRI rather than suppression of scanner-associated
information within MRI representations.
Consequently, a model may appear more scanner-invariant
simply because it relies less on imaging.
Gating weights alone may not adequately distinguish
these mechanisms.
Furthermore, differences in checkpoint-selection
protocols complicate attribution of performance
degradation to adversarial learning
\citep{gulrajani2021domainbed}.

Using data from 1,158 participants in the Parkinson's
Progression Markers Initiative (PPMI), we evaluate
210 non-cognitive predictors, regional brain volumes,
fractal dimensions, and representations from five
pretrained MRI encoders for estimating baseline
cognitive performance. We address three research
questions:

\noindent\textbf{(1) Does MRI improve cognitive prediction}
beyond clinical measures across seen and unseen scanner
groups?
We evaluate incremental MRI utility using scanner-label
controls, harmonization, scanner adjustment,
within-scanner analysis, and held-out scanner groups.

\noindent\textbf{(2) Does reduced scanner predictability
reflect suppression of scanner-associated information
or reduced reliance on MRI?}
We examine linear and nonlinear scanner predictability,
imaging and fused representations, gating weights,
and prediction sensitivity to MRI removal.

\noindent\textbf{(3) How do scanner-adversarial learning
and checkpoint-selection constraints affect predictive
performance and learned representations?}
We use matched non-adversarial controls to examine
their effects on prediction, scanner predictability,
gating weights, and MRI reliance.

As a complementary investigation, we evaluate robustness
to unavailable MRI representations using training-time
masking and prediction consistency regularization.

\section{Related Work}
\label{sec:related_work}

\noindent\textbf{MRI-based cognitive prediction in Parkinson's disease.}
Previous studies have investigated clinical, dopaminergic,
biological, and structural MRI biomarkers of cognitive
decline in PD
\citep{schrag2017clinical,harvey2022prediction,
caspell2017multimodal,zeighami2019prognostic}.
Complementing these prognostic studies, we examine
incremental MRI utility for estimating baseline cognition.

\noindent\textbf{MRI foundation models and shortcut learning.}
Pretrained MRI foundation models enable downstream
transfer \citep{brainiac2026}, but medical imaging
models may exploit environment-specific shortcuts
\citep{geirhos2020shortcut,degrave2021shortcuts}.
Recent studies identify batch-associated variability
and limited cross-scanner reproducibility in
neuroimaging embeddings
\citep{tao2026batch,crossscanner2026}.
We examine the downstream predictive consequences
of such acquisition-associated information.

\noindent\textbf{Scanner harmonization and domain generalization.}
Statistical harmonization and adversarial learning
address acquisition-associated variability
\citep{fortin2018harmonization,ganin2016domain,
dinsdale2021unlearning}, although domain invariance
does not guarantee successful transfer
\citep{zhao2019invariant}.
Building on the importance of model-selection protocols
established by DomainBed \citep{gulrajani2021domainbed},
we examine checkpoint-selection constraints introduced
by adversarial training schedules.

\noindent\textbf{Multimodal fusion and missing-modality robustness.}
Multimodal learning integrates heterogeneous inputs
\citep{baltrusaitis2019multimodal}, with adaptive gating
enabling input-dependent modality weighting
\citep{arevalo2017gated}.
Modality dropout, shared latent spaces, and consistency
learning address incomplete inputs
\citep{neverova2016moddrop,havaei2016hemis,tong2026cloe}.
We distinguish scanner predictability from functional
modality reliance and evaluate robustness to unavailable
MRI representations.

\section{Methods}
\label{sec:methods}

\subsection{PPMI Cohort and Cognitive Outcomes}
\label{subsec:ppmi_cohort}

We used data from the Parkinson's Progression Markers
Initiative (PPMI)
\citep{marek2011ppmi,marek2018ppmi}.
Of 1,769 PD participants with sufficient baseline
cognitive assessments, 1,165 had complete MRI
representations. Excluding seven participants without
confirmed enrollment status yielded 1,158 participants.
Six neuropsychological test scores spanning five
cognitive domains were standardized relative to
demographically expected performance using normative
regression models fitted exclusively on healthy
controls ($n=341$), adjusting for age, age squared,
sex, and education \citep{weintraub2015}.
The prediction target was the mean standardized score
across available cognitive domains, requiring at least
four of five domains, with lower scores indicating
poorer cognitive performance.

To reduce target leakage, cognitive assessments and
diagnosis-related cognitive variables were excluded
from the predictors. Clinical measurements were obtained from two assessment
visits: screening (SC) and baseline (BL), where SC
precedes BL. For non-laboratory measurements, BL values
were used when available, with SC values used otherwise.
Laboratory measurements were averaged across valid
SC and BL records. Time-invariant traits were obtained irrespective of
visit date, while medication and medical-condition
logs were restricted to entries active during the
baseline cognitive assessment month
(Appendix~\ref{app:data_integrity}).
Thus, the task represents retrospective estimation
of baseline cognition rather than prognostic prediction.
Detailed cohort selection, normative scoring,
outcome construction, and reliability analyses
are provided in Appendix~\ref{app:cohort}.

\vspace{-5mm}
\subsection{Clinical and MRI Representations and Predictive Models}
\label{subsec:representations}

\noindent\textbf{Input representations.}
We consider four types of input representations:
210 non-cognitive clinical predictors,
100 SynthSeg regional volumes plus intracranial
volume (ICV), 33 fractal dimension (FD)
descriptors, and pretrained MRI embeddings.
All MRI representations are derived from the same
T1-weighted scan per participant.
We evaluate frozen embeddings from five pretrained
encoders: Neuro-JEPA \citep{huang2026neurojepa},
MedicalNet \citep{chen2019med3d},
MedGemma \citep{sellergren2025medgemma},
BrainIAC \citep{brainiac2026}, and
Neuro-SimCLR \citep{kaczmarek2025neurosimclr}.
Detailed feature definitions and extraction
procedures are provided in
Appendix~\ref{app:features}.

\noindent\textbf{Predictive models.}
We evaluate four model families:
(1) clinical-only prediction,
(2) individual MRI-only prediction,
(3) conventional multimodal prediction using
early and late fusion, and
(4) neural multimodal prediction using adaptive
gated fusion and its extensions.
The first three establish reference performance
and incremental MRI utility, while the fourth
enables investigation of learned representations,
scanner-adversarial training, and missing MRI
inputs. Input preprocessing happens as follows.
For model family (1), clinical features undergo
median imputation and standardization.
For families (2) and (3), regional volumes are
ICV-normalized and log-transformed, and MRI features
undergo demographic residualization to remove
modeled effects of age, age squared, sex, and
education. 
For family (4), raw regional volumes with ICV,
FD descriptors, and clinical features are standardized,
with clinical missing values median-imputed.
Neuro-JEPA and MedicalNet embeddings are standardized,
each reduced to 32 principal components, and
concatenated into a 64-dimensional input block.
The default neural configurations use neither
demographic residualization nor harmonization.
Additional gated-fusion controls evaluate
demographic residualization alone and harmonization
using ComBat followed by residualization
(Section~\ref{subsec:scanner_harmonization}).
Preprocessing transformations are fitted exclusively
on training data, excluding internal validation
patients for neural fusion. Complete preprocessing
specifications are provided in
Appendix~\ref{app:features}.

\vspace{-3mm}
\subsection{Scanner Effects and Harmonization}
\label{subsec:scanner_harmonization}

Participants were grouped by scanner manufacturer
and field strength, pooling groups with fewer
than 40 participants into OTHER, yielding six
acquisition groups ($n=48$--$716$).
These groups capture coarse acquisition differences
rather than individual sites or scanner models.
Acquisition-associated information was quantified
using linear (multinomial logistic regression)
and nonlinear (class-balanced histogram gradient
boosting) scanner probes before and after harmonization,
with a matched preprocessing control without
harmonization. Probes were trained and tested on disjoint patients
using the first repeat of five-fold cross-validation
(six-class chance balanced accuracy: $16.7\%$).
ComBat \citep{johnson2007combat,fortin2017dti,
fortin2018harmonization} adjusts batch-specific
location and scale effects, while CovBat
\citep{chen2022covbat} additionally addresses
covariance differences through principal-component
adjustment. Both were fitted separately to each
MRI representation using training patients,
preserving age, age squared, sex, and education
without cognitive outcomes.

Scanner-associated predictive effects were assessed
using scanner-label-only prediction, clinical
predictors augmented with scanner indicators,
scanner-adjusted MRI representations, and
within-scanner retraining on Siemens~3T ($n=716$).
Leave-one-scanner-group-out (LOSO) evaluation
excluded the held-out acquisition group from
preprocessing, training, and model selection,
omitting statistical harmonization for unseen batches.
We evaluate group-specific, unweighted,
patient-weighted, and pooled performance.
Detailed protocols are provided in
Appendix~\ref{app:scanner}.

\begin{figure}[t]
\centering
\includegraphics[width=0.85\linewidth]{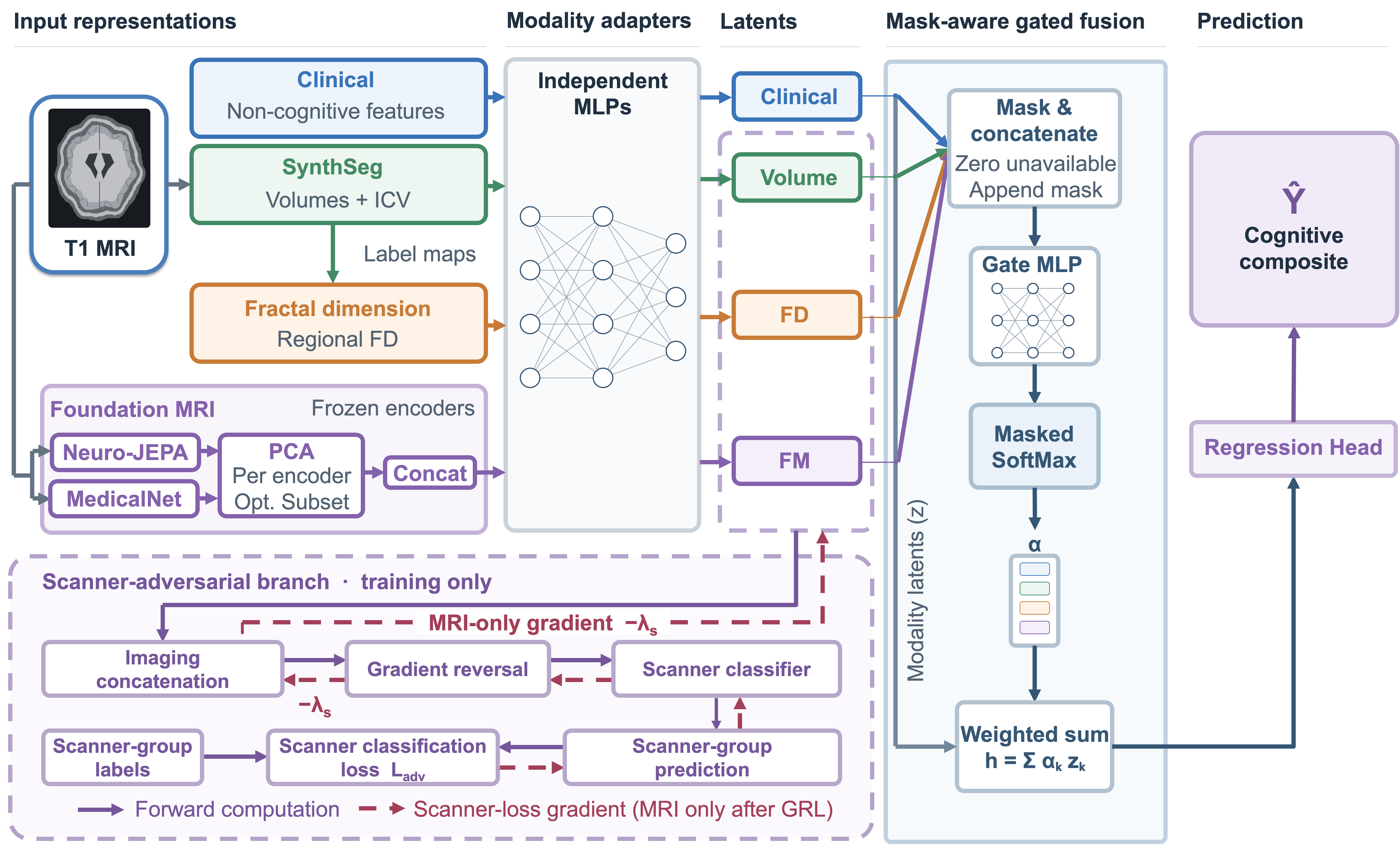}
\caption{\textbf{Adaptive multimodal fusion.}
Modality-specific adapters and mask-aware gating
integrate clinical and MRI representations for
cognitive prediction. The optional scanner-adversarial
branch operates only during training.}
\label{fig:architecture}
\vspace{-5mm}
\end{figure}

\subsection{Adaptive Multimodal Fusion}
\label{subsec:ramf_architecture}

For participant $i$, modality-specific two-layer MLPs
map the four input blocks to representations
$\mathbf{z}_i^{(k)}\in\mathbb{R}^{32}$,
$k=1,\ldots,4$.
A binary mask $\mathbf{m}_i\in\{0,1\}^{4}$ indicates
block availability, with the clinical block always
retained ($m_{i,1}=1$).
A gating network receives the masked adapter outputs
and $\mathbf{m}_i$, producing patient-specific
weights $\boldsymbol{\alpha}_i$.
Masked softmax assigns zero weight to unavailable
blocks and ensures $\sum_{k=1}^{4}\alpha_{i,k}=1$.
The fused representation is
\begin{equation}
\mathbf{h}_i =
\sum_{k=1}^{4}\alpha_{i,k}\mathbf{z}_i^{(k)}
\in\mathbb{R}^{32},
\label{eq:gated_fusion}
\end{equation}
which a shallow regression head maps to the
cognitive prediction $\widehat{y}_i$.

In adversarial variants, the concatenated imaging
representation
$\mathbf{v}_i =
\mathbf{z}_i^{(2)}\Vert
\mathbf{z}_i^{(3)}\Vert
\mathbf{z}_i^{(4)}\in\mathbb{R}^{96}$
passes through a gradient-reversal layer (GRL)
\citep{ganin2016domain} and scanner classifier.
Gradient reversal encourages the imaging adapters
to learn features that are less predictive of
scanner group.
The adversary targets imaging representations to
avoid directly suppressing acquisition-associated
information in clinical features.
Scanner-loss gradients update neither the clinical
adapter nor the gating network.
The adversarial branch is omitted at inference
(Figure~\ref{fig:architecture}).

\noindent\textbf{Training objectives and optimization.}
Training-time masking removes one, two, or three
MRI blocks per patient with probabilities
$0.7$, $0.2$, and $0.1$, respectively, retaining
the clinical block. The combined objective is
\begin{equation}
\mathcal{L}_{\mathrm{total}}
=
\mathcal{L}_{\mathrm{cog}}
+
\lambda_c\mathcal{L}_{\mathrm{con}}
+
\mathbb{I}_{\mathrm{adv}}\mathcal{L}_{\mathrm{adv}},
\label{eq:total_loss}
\end{equation}
where $\mathcal{L}_{\mathrm{cog}}$ sums full-input
and, when enabled, masked-input prediction MSE.
Consistency regularization penalizes disagreement
between masked predictions and stop-gradient
full-input predictions ($\lambda_c=0.01$ when
enabled, zero otherwise).
The scanner cross-entropy $\mathcal{L}_{\mathrm{adv}}$
is unscaled; $\lambda_s$ scales the reversed imaging
gradient exclusively within the GRL.
The indicator $\mathbb{I}_{\mathrm{adv}}$ activates
scanner loss only when adversarial training is
enabled and $\lambda_s>0$.
The default GRL schedule comprises 20 disabled
epochs and a 30-epoch ramp to
$\lambda_{s,\max}=0.1$.
Adversarial checkpoints become eligible for selection
at epoch~50, with the same restriction imposed on
the corresponding non-adversarial controls. Model selection uses
validation patients exclusively from the outer
training partition.

We evaluate standard gated fusion and extensions
with masking, consistency, and scanner-adversarial
learning, denoting the configuration with all three
components as Reliability-Aware Multimodal Fusion
(RAMF). Detailed architecture and optimization
specifications are provided in
Appendices~\ref{app:fusion_architecture}
and~\ref{app:training_optimization}.

\vspace{-3mm}
\section{Experiments}

\subsection{Experimental Setup and Baselines}
\label{subsec:experimental_setup}

\noindent\textbf{Evaluation protocol.}
Experiments use the locked cohort ($n=1{,}158$)
and three repeats of five-fold patient-level
cross-validation (seeds 2026--2028).
Participants are jointly stratified by scanner
group and cognitive performance, with the
continuous cognitive composite divided into
quartiles for stratification only.
All models use shared partitions, with
preprocessing, model selection, and stacking
restricted to the corresponding training partitions.

\noindent\textbf{Model configurations and evaluation.}
Following Section~\ref{subsec:representations},
family (1) averages elastic-net and histogram
gradient-boosting predictions, while family (2)
uses ridge regression. Family (3) evaluates early
fusion through feature concatenation and late fusion
through non-negative stacking of inner three-fold
out-of-fold predictions. Main4 combines clinical
predictions with those from four MRI representations
(SynthSeg, FD, Neuro-JEPA, and MedicalNet), whereas
the all-source stack includes all seven MRI
representations.

Family (4) evaluates standard gated fusion, masking
only, masking with consistency regularization,
adversary, and full RAMF, alongside duration-matched
controls and retrained representation ablations.
Neural scanner probes are fitted independently
within each outer fold, and missing-representation
robustness is evaluated using frozen checkpoints.
Detailed protocols are provided in
Appendices~\ref{app:implementation}
and~\ref{app:robustness}.

\noindent\textbf{Metrics and statistical inference.}
We report $R^2$, MAE, and RMSE from pooled
out-of-fold predictions within each repeat,
averaged across repeats.
Paired $\Delta R^2$ comparisons use corrected
resampled $t$-tests \citep{nadeau2003inference}
on 15 fold contributions and patient-level
bootstrap intervals \citep{efron1993bootstrap}
(2,000 resamples), targeting the same
repeat-averaged pooled estimand.
Confidence intervals are nominal, whereas
statistical support requires Holm-adjusted
\citep{holm1979simple}
$p < 0.05$ for both the corrected $t$-test
and bootstrap test.
Statistical procedures and LOSO aggregation
are in
Appendices~\ref{app:statistical_procedures}
and~\ref{app:loso_protocol}.

\subsection{Scanner-Confounding Analysis}
\label{subsec:scanner_confounding_results}

\noindent\textbf{Acquisition-associated predictive effects.}
Scanner-label-only prediction achieved $R^2=0.033$,
versus $0.002$ for enrollment year alone.
Adding scanner indicators to clinical predictors
yielded a statistically supported gain
($\Delta R^2=0.013$, 95\% CI $[0.006,0.020]$).
Scanner group remained associated with cognitive
performance after adjusting for demographics,
enrollment year (linear and quadratic terms),
and cross-fitted clinical predictions
(partial $R^2=0.025$; nested $F$-test $p<0.001$,
permutation $p=0.001$;
Appendix~\ref{app:scanner_controls}).

\begin{figure}[t]
    \centering
    \includegraphics[width=\linewidth]{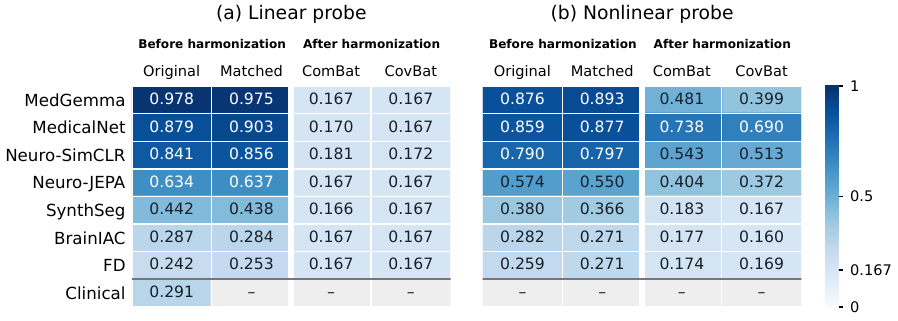}
    \caption{\textbf{Scanner predictability before and after harmonization.}
Balanced accuracy of linear and nonlinear probes on
held-out patients. Matched denotes identical preprocessing
without harmonization. Chance accuracy is $0.167$.
The clinical reference uses first-repeat PCA preprocessing
(Appendix~\ref{app:scanner_probes}).}
    \label{fig:scanner_probe_summary}
    \vspace{-5mm}
\end{figure}

\noindent\textbf{Scanner predictability of MRI representations.}
Unharmonized MRI representations exhibit substantial
scanner predictability, reaching balanced accuracy
of $0.978$ for MedGemma
(Figure~\ref{fig:scanner_probe_summary}).
ComBat and CovBat reduce linear probe performance
to near chance, but nonlinear scanner predictability
persists for MedicalNet, MedGemma, Neuro-SimCLR,
and Neuro-JEPA. For MedicalNet, nonlinear balanced
accuracy remains $0.738$ after ComBat and $0.690$
after CovBat. Matched preprocessing without harmonization changes
balanced accuracy by at most 0.024, suggesting that
harmonization accounts for most of the observed
reductions.
Thus, near-chance linear scanner predictability
does not establish acquisition invariance.

\begin{figure}[t]
    \centering
    \includegraphics[width=\linewidth]{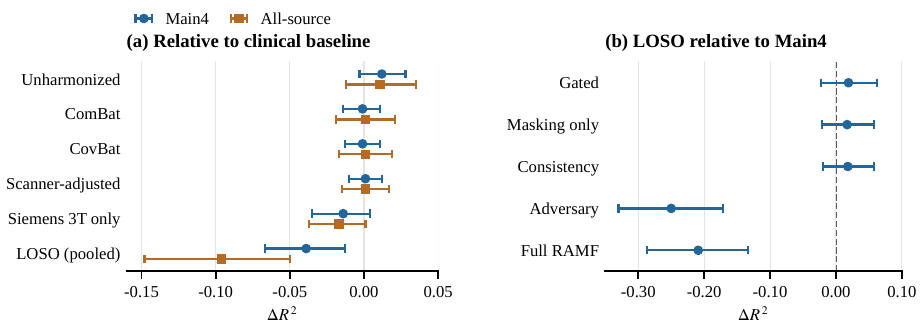}
    \caption{\textbf{Incremental MRI utility and cross-scanner generalization.}
(a) Paired $\Delta R^2$ relative to the clinical baseline
under scanner controls.
(b) Pooled LOSO $\Delta R^2$ relative to Main4 late fusion.
Error bars denote nominal 95\% bootstrap confidence
intervals, with LOSO resampling stratified by acquisition
group. Extended results appear in
Appendices~\ref{app:scanner_controls} and~\ref{app:loso_results}.}
    \label{fig:scanner_utility_loso}
    \vspace{-9mm}
\end{figure}

\noindent\textbf{Incremental predictive utility under scanner controls.}
Neither Main4 nor the all-source stack reliably
improves upon clinical-only prediction under any
evaluated scanner control
(Figure~\ref{fig:scanner_utility_loso}(a)).
Small gains without harmonization diminish after
harmonization and scanner adjustment, becoming
negative in within-scanner and pooled LOSO evaluation.
Extended results are provided in
Appendix~\ref{app:scanner}. Figure~\ref{fig:scanner_utility_loso}(b) compares
neural fusion configurations under LOSO evaluation,
as discussed in Section~\ref{subsec:cross_scanner_results}.

\noindent\textbf{Scanner predictability of learned representations.}
Relative to standard gated fusion, full RAMF reduces
fused scanner balanced accuracy from $0.566$ to
$0.211$, while imaging scanner balanced accuracy
increases from $0.631$ to $0.693$
(Figure~\ref{fig:primary_oof}).
The concurrent increase in mean clinical gating
weight from $0.451$ to $0.848$--$0.956$ across
adversarial configurations suggests that reduced
fused scanner predictability may partly reflect
preferential clinical routing rather than removal
of scanner-associated imaging information
(Appendix~\ref{app:gating_weights}).

\vspace{-3mm}
\subsection{Predictive Performance and Ablations}
\label{subsec:predictive_performance}

\begin{figure}[t]
    \centering
    \includegraphics[width=\linewidth]{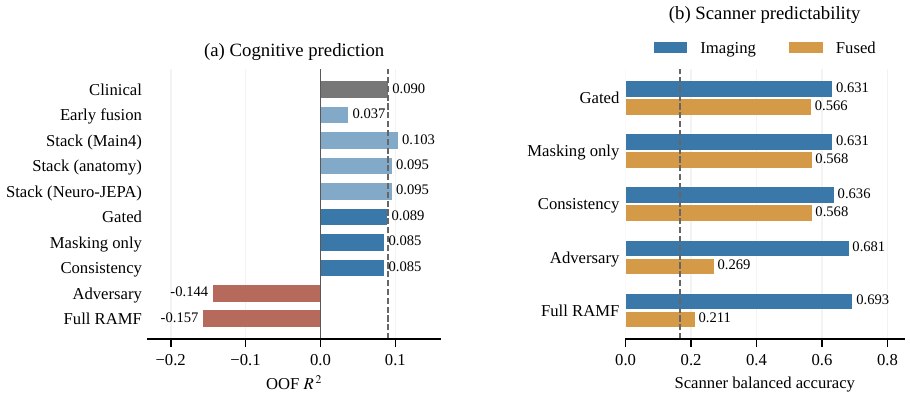}
    \caption{\textbf{Cognitive prediction and scanner
    predictability.}
    (a) Out-of-fold cognitive prediction performance
    across three repeats of five-fold cross-validation
    ($n=1{,}158$).
    (b) Independent linear scanner probes on imaging
    and fused representations.
    Dashed lines denote the clinical-only $R^2$
    reference ($0.090$) and six-class balanced-accuracy
    reference ($0.167$), respectively.
    Extended metrics appear in
    Appendices~\ref{app:prediction}
    and~\ref{app:scanner}.}
    \label{fig:primary_oof}
    \vspace{-5mm}
\end{figure}

\noindent\textbf{Incremental predictive utility.}
Standard gated fusion achieved $R^2=0.089$,
compared with $0.090$ for clinical-only prediction.
Neither gated fusion nor its masking and consistency
extensions demonstrated statistically supported
advantages over clinical-only or late-fusion
prediction (Figure~\ref{fig:primary_oof}).
Demographic residualization alone yielded $R^2=0.084$,
whereas adding ComBat reduced $R^2$ to $0.057$
($\Delta R^2=-0.032$ relative to standard gated fusion,
nominal 95\% CI $[-0.049,-0.016]$), despite reducing
linear scanner-probe balanced accuracies to $0.235$
(imaging) and $0.190$ (fused)
(Appendix~\ref{app:neural_harmonization}).
Neither expanding gated fusion to all five encoders
($R^2 = 0.085$) nor selecting the two encoders with
the lowest linear scanner predictability
($R^2 = 0.070$) yielded a statistically supported
improvement over standard gated fusion.
Relative to standard gated fusion, adversarial
fusion and full RAMF substantially degraded
performance ($\Delta R^2=-0.233$ and $-0.246$;
95\% CIs $[-0.287,-0.185]$ and
$[-0.298,-0.197]$, respectively;
Holm-adjusted $p\leq0.012$ for both tests).
Extended paired comparisons and representation
ablations are provided in
Appendices~\ref{app:prediction}
and~\ref{app:robustness}.

\begin{table}[t]
\centering
\footnotesize
\caption{\textbf{Checkpoint-selection and adversarial
learning diagnostics.}
BA: scanner-probe balanced accuracy.
Clin.\ gate: mean internal-validation clinical weight.
$D_{\mathrm{MRI}}$: mean absolute prediction change
after all-MRI removal.}
\label{tab:duration_lambda}
\begin{tabular}{@{}lccccc@{}}
\toprule
& & \multicolumn{2}{c}{\textbf{Scanner BA}} & & \\
\cmidrule(lr){3-4}
\textbf{Configuration} &
\textbf{$R^2$} &
\textbf{Imaging} &
\textbf{Fused} &
\textbf{Clin.\ gate} &
\textbf{$D_{\mathrm{MRI}}$} \\
\midrule
Gated
 & 0.089 & 0.631 & 0.566 & 0.451 & 0.141 \\
Gated min10
 & -0.047 & 0.637 & 0.464 & 0.633 & 0.147 \\
Gated min50
 & -0.090 & 0.625 & 0.376 & 0.645 & 0.154 \\
Adversary
 & -0.144 & 0.681 & 0.269 & 0.848 & 0.058 \\
\bottomrule
\end{tabular}
\vspace{-5mm}
\end{table}

\noindent\textbf{Checkpoint selection and functional modality reliance.}
Delaying non-adversarial checkpoint selection
until epochs 10 and 50 reduced $R^2$ to
$-0.047$ and $-0.090$, respectively.
The latter numerically reproduces approximately
$77\%$ of the default adversarial performance gap
(Table~\ref{tab:duration_lambda}).
Short-ramp adversarial configurations
($R^2=-0.064$ to $-0.065$) remained closer to
their duration-matched control than to
early-stopped gated fusion
(Appendix~\ref{app:implementation}).

Checkpoint-selection constraints alone reduced
fused scanner balanced accuracy ($0.566$ to $0.376$)
and increased clinical gating weight
($0.451$ to $0.645$), with approximately unchanged
imaging scanner predictability.
However, prediction sensitivity to MRI removal
did not decrease ($0.141$ to $0.154$).
Adversarial fusion instead reduced both fused
scanner predictability ($0.269$) and MRI-removal
sensitivity ($0.058$), despite increased imaging
scanner predictability ($0.681$).

Thus, lower fused scanner predictability and
higher clinical gating weights do not necessarily
indicate reduced reliance on MRI. Extended diagnostics are
provided in
Appendices~\ref{app:checkpoint_diagnostics}
and~\ref{app:mri_removal_sensitivity}.

\subsection{Cross-Scanner Generalization}
\label{subsec:cross_scanner_results}

Under LOSO evaluation, gated fusion did not reliably
outperform Main4 late fusion
($\Delta R^2=0.019$; confidence interval includes zero;
Figure~\ref{fig:scanner_utility_loso}(b)).
Masking and consistency regularization yielded
similar descriptive gains, whereas adversarial
fusion and full RAMF substantially underperformed
late fusion.
Performance varied across acquisition groups,
indicating that adaptive fusion does not consistently
overcome acquisition-associated distribution shift.
Group-specific performance and unweighted mean
$R^2$ are reported in
Appendix~\ref{app:loso_results}.

\subsection{Missing-Representation Robustness}
\label{subsec:missing_representation_results}

Under frozen-checkpoint inference, training-time
masking descriptively improved $R^2$ relative to
standard gated fusion under every evaluated
missing-representation condition.
Only the nominal 95\% confidence interval for
SynthSeg removal excluded zero
($\Delta R^2=0.013$, 95\% CI $[0.0005,0.025]$).
These exploratory intervals are unadjusted for
multiple comparisons.
Consistency regularization changed $R^2$ by at most
$0.004$ relative to masking alone, with all intervals
including zero.
With all MRI representations removed, standard gated,
masking-only, and consistency configurations achieved
$R^2=-0.001$, $0.012$, and $0.016$, respectively,
remaining below the dedicated clinical baseline
($R^2=0.090$).
Full RAMF remained negative under every evaluated mask.
Thus, training-time masking modestly reduces
performance deterioration but does not match
dedicated clinical-only prediction when MRI
is unavailable.
Extended $R^2$ results are provided in
Appendix~\ref{app:test_time_missing_results}.

\section{Discussion and Conclusion}

\noindent\textbf{Incremental MRI utility.}
Modest MRI gains cannot be excluded, but the upper
95\% confidence limits for Main4 gains were $0.028$
without harmonization and at most $0.012$ after
harmonization or scanner adjustment.
Scanner indicators provided statistically supported
gains, whereas MRI gains diminished under scanner-aware
controls. Neither greater embedding diversity nor
lower linear scanner predictability improved prediction
reliably.

\noindent\textbf{Fusion and robustness.}
Adaptive gating showed no statistically supported
advantage over late fusion on unseen scanner groups.
Training-time masking descriptively improved robustness
to missing MRI inputs but did not match clinical-only
prediction when all MRI inputs were unavailable.

\noindent\textbf{Adversarial learning and MRI reliance.}
ComBat followed by residualization reduced linear
scanner predictability and MRI-removal sensitivity.
Checkpoint-selection constraints reduced fused scanner
predictability without reducing MRI-removal sensitivity,
whereas adversarial training reduced MRI-removal
sensitivity despite increased imaging scanner
predictability. Thus, neither fused scanner
predictability nor gating weights alone adequately
characterize MRI reliance.

\noindent\textbf{Limitations.}
Limitations arise from a single multicenter cohort,
imbalanced acquisition groups, incomplete site
characterization, preprocessing differences, frozen
encoders, potential PPMI pretraining overlap,
segmentation quality variation, and simulated
missingness. Inference-time removal may induce
distribution shift. Future work should examine
independent cohorts, matched preprocessing,
encoder adaptation, and longitudinal outcomes.

Our findings motivate three evaluation practices:
(i) assess incremental MRI utility against clinical-only
baselines on seen and unseen scanner groups;
(ii) separately probe imaging and fused representations
using linear and nonlinear classifiers and assess
prediction sensitivity to MRI removal; and
(iii) match checkpoint-selection and early-stopping
protocols when evaluating adversarial learning.
\midlacknowledgments{
Data used in the preparation of this article was
obtained on 2026-11-04 from the Parkinson's
Progression Markers Initiative (PPMI) database
(\url{https://www.ppmi-info.org/access-data-specimens/download-data}),
RRID:SCR\_006431.
For up-to-date information on the study, visit
\url{https://www.ppmi-info.org}.

PPMI -- a public-private partnership -- is funded
by the Michael J. Fox Foundation for Parkinson's
Research and funding partners, including
AbbVie, Alamar Biosciences,
Aligning Science Across Parkinson's (ASAP),
Arrowhead Pharma, Arvinas, AskBio, BIAL,
BioArctic, Biohaven, BlueRock Therapeutics,
Bristol Myers Squibb, Calico Labs,
Capsida Biotherapeutics, Critical Path Institute,
DaCapo Brainscience, Denali,
Edmond J. Safra Foundation, Eli Lilly,
Gain Therapeutics, GE Healthcare, Genentech,
GSK, Insitro, Johnson \& Johnson Innovative Medicine,
Lundbeck, Merck, Neumora, Neuron23, Novartis,
Olink, Regeneron, Roche, Sanofi, Tenvie, UCB,
Vanqua Bio, Voyager Therapeutics, and
The Weston Family Foundation.
}

\section*{Code and Data Availability}

Upon acceptance, we will publicly release the
experimental code, including cohort construction,
clinical and MRI feature extraction, preprocessing,
conventional and neural prediction pipelines,
harmonization, and statistical evaluation, together
with configuration files, software dependencies,
and execution instructions.

The data supporting this study are available to
qualified researchers through the PPMI database,
subject to its data access procedures and Data Use
Agreement. To facilitate reproducibility, the
released code will include instructions for
regenerating the analytical cohort, feature
representations, and evaluation partitions using
authorized PPMI data.

\section*{Ethics Statement}

This study involved secondary analysis of existing
data from the Parkinson's Progression Markers
Initiative (PPMI). The original PPMI study obtained
institutional ethics approval and informed consent
from participants. Data were accessed and analyzed
in accordance with the PPMI Data Use Agreement.

\section*{Declaration of AI-Assisted Technologies}

Generative AI tools (ChatGPT, OpenAI) were used
to assist with manuscript organization, language
editing, and presentation of experimental results.
The authors reviewed and verified the resulting
content and take full responsibility for the
scientific findings and conclusions.

\bibliography{midl-samplebibliography}

\appendix

\section{Additional Cohort and Cognitive Outcome Details}
\label{app:cohort}

\subsection{Participant Selection and Cohort Characteristics}
\label{app:participant_selection}

PPMI tabular data were downloaded between October~19
and November~4, 2026, together with the August~10,
2026 curated data cut. Cohort membership, enrollment
date, and status were obtained from the Participant
Status table.
Baseline (BL) assessments were preferred, with
screening (SC) fallback, except laboratory
measurements, as detailed in Appendix~\ref{app:clinical_features}. Of 1,769 eligible PD
participants, 1,165 had complete MRI representations
and 1,158 had confirmed enrollment. All four
representation blocks were available before
experimental masking. An additional 341 healthy
controls were used exclusively for normative scoring.
The first eligible baseline or screening 3D
T1-weighted MRI series was identified using series
descriptions rather than header weighting.
MRI-to-cognition matching was visit-based rather
than day-based. No SynthSeg QC exclusion threshold
was applied, and no DICOM-to-NIfTI conversion
failures occurred in the retained scans.

Table~\ref{tab:cohort_scanner} summarizes the cohort.

\begin{table}[htbp]
\centering
\footnotesize
\caption{\textbf{PPMI cohort characteristics and
scanner-group distribution.}}
\label{tab:cohort_scanner}
\begin{tabular}{@{}lclc@{}}
\toprule
\textbf{Characteristic} & \textbf{Value} &
\textbf{Scanner group} & \textbf{$n$ (\%)} \\
\midrule
Patients & 1,158
 & Siemens 3\,T & 716 (61.8) \\
Age (mean $\pm$ SD) & $63.2\pm9.6$
 & GE 3\,T & 130 (11.2) \\
Male / female & 721 / 437
 & Siemens 1.5\,T & 101 (8.7) \\
Education (years) & $16.2\pm3.2$
 & Philips 3\,T & 97 (8.4) \\
 & & GE 1.5\,T & 66 (5.7) \\
 & & Other & 48 (4.1) \\
\bottomrule
\end{tabular}
\end{table}

\subsection{Cognitive Assessments and Normative Scoring}
\label{app:cognitive_scoring}

Six neuropsychological measurements represent five
cognitive domains \citep{weintraub2015}:
memory (HVLT-R total and delayed recall),
processing speed (SDMT), language (semantic fluency,
animals), visuospatial function (Benton JLO), and
executive function/working memory (Letter-Number
Sequencing). Unlike \citet{weintraub2015}, semantic
fluency is treated as a separate language domain.

For each assessment, an ordinary least-squares
normative model was fitted using healthy controls:
\begin{equation}
    \widehat{s} =
    \beta_0+\beta_1a+\beta_2a^2+
    \beta_3\mathrm{sex}+\beta_4e,
    \label{eq:norm}
\end{equation}
where $a=(\mathrm{Age}-65)/10$,
$e=(\mathrm{Education}-16)/4$, and sex is coded
as male $=1$, female $=0$.
Standardized scores were computed as
\begin{equation}
    z=\frac{s-\widehat{s}}{\widehat{\sigma}},
    \label{eq:z}
\end{equation}
where $\widehat{\sigma}$ is the healthy-control
residual standard deviation using $n_t-5$ degrees
of freedom ($n_t=341$, except Benton JLO,
$n_t=339$).

HVLT-R trial scores above 12 were set to missing.
Total recall required all three learning trials.
The memory-domain score averaged standardized total
and delayed recall scores when both were available;
otherwise, the domain was missing.

The cognitive composite averages the available
standardized domain scores:
\begin{equation}
    C_i=
    \frac{1}{|\mathcal{D}_i|}
    \sum_{d\in\mathcal{D}_i}z_{id},
    \qquad |\mathcal{D}_i|\geq4,
    \label{eq:cognitive_composite}
\end{equation}
where $\mathcal{D}_i$ denotes the available domains.
Five domains were available for 1,149 participants
and four for nine participants.
Lower scores indicate poorer cognitive performance.

\subsection{Cognitive Outcome Reliability}
\label{app:cognitive_reliability}

Among 310 healthy controls with baseline and
12-month cognitive composites, test--retest
Pearson correlation was $0.82$
(bootstrap 95\% CI: $0.78$--$0.86$).
This estimate contextualizes measurement variability
and potential longitudinal changes rather than
establishing an upper bound on predictive $R^2$.

\subsection{Patient Matching and Temporal Data Integrity}
\label{app:data_integrity}

Clinical, cognitive, and imaging records were
matched by participant identifier.
Baseline measurements were preferred over screening
measurements, except laboratory measurements,
which were averaged across valid screening and
baseline records
(Appendix~\ref{app:clinical_features}).

The 210 clinical predictors comprise 126 baseline
or screening measurements, 46 time-invariant traits,
34 predictors derived from dated clinical logs,
and four availability indicators. Time-invariant
traits could be obtained irrespective of visit date,
except education, which was never taken from a later
visit. Medication and medical-condition logs included
only entries active during the baseline cognitive
assessment month. Cognitive test scores, MoCA items,
cognitive diagnoses, dementia medications, and
NP1COG were excluded.

\noindent\textbf{Cumulative-log sensitivity.}
Removing the 34 log-derived predictors
(levodopa-equivalent daily dose, 16 medication-class
indicators, one medication count, and
16 medical-condition counts) yielded 176 predictors.
Using the same folds, clinical-only performance
remained comparable ($R^2=0.091$ versus $0.090$).
Main4 gains were $\Delta R^2=0.012$
(95\% CI $[-0.003,0.028]$) without harmonization
and $-0.001$ (95\% CI $[-0.013,0.011]$) after
ComBat. No prespecified stack met the statistical
support criterion
(Table~\ref{tab:prespecified_families}).
The principal conclusions were unchanged.

\section{Feature Extraction and Preprocessing}
\label{app:features}

\subsection{Clinical Feature Construction}
\label{app:clinical_features}

The 210 clinical predictors comprise demographics (3),
MDS-UPDRS Part~I non-motor items (13), daily function
(18), motor examination (8), DaTscan (4), blood tests
(14), non-motor scales (24), medications (18), clinical
history (67), genetics and family history (37), and
availability indicators (4). The complete clinical predictor inventory is provided
in Appendix~\ref{app:clinical_inventory}.
None of the 210 clinical predictors directly encodes
acquisition site, scanner metadata, or administrative
identifiers. \par\noindent\textbf{Laboratory predictors.}
The 14 laboratory-derived predictors comprised
13 blood test measurements and the
neutrophil-to-lymphocyte ratio (NLR).
Laboratory measurements were averaged across valid
screening and baseline records from the current
and archived blood chemistry tables.
A single available measurement was retained when
only one was available.

NLR was calculated as the ratio of mean neutrophil
to mean lymphocyte measurements, after applying
plausibility ranges to the respective means.
NLR was marked missing if either component was
missing or the lymphocyte mean was zero.

MDS-UPDRS Part~III ON-state examinations were preferred
when both medication states were available.
Impossible PPMI codes and out-of-range UPDRS items
were set to missing. UPDRS~I/II totals were recomputed
when at least 80\% of cleaned items were observed.
The GDS memory item and cognitive predictors were
excluded, as described in
Appendix~\ref{app:data_integrity}.

Ordinal and binary codes remained numeric.
Scanner indicators were one-hot encoded using
training-partition levels. Clinical missing values
were median-imputed and continuous features
standardized using training-partition statistics.
Availability indicators distinguished missing
DaTscan, laboratory, genetic, and APOE/LRRK2
measurements from observed values.

\subsection{MRI Acquisition and Image Selection}
\label{app:mri_acquisition}

MRI selection followed Appendix~\ref{app:participant_selection}.
DICOM series were converted using dcm2niix with
gzip compression and BIDS sidecars enabled.
Candidate series names matched 3D, MPRAGE, FSPGR,
SPGR, EFGRE3D, T1, or BRAVO, excluding reformats
and 2D localizers/scouts. The matching series with
the most DICOM files was selected, with sole-series
fallback when no name matched. One 3D T1-weighted
NIfTI was retained per participant.

No additional reorientation, resampling, intensity
normalization, skull-stripping, or registration
preceded SynthSeg. Foundation-model encoders used
their own preprocessing
(Appendix~\ref{app:foundation_embeddings}).
The exact dcm2niix version was not recorded.

\subsection{SynthSeg-Derived Regional Volumes}
\label{app:synthseg}

Regional volumes were extracted using SynthSeg
\citep{billot2023synthseg,billot2023robust}
in FreeSurfer v7.4.1 (SynthSeg-robust~2.0,
robust and parcellation flags enabled).
A separate robust-only run produced non-parcellated
label maps for FD estimation.
The volumetric inventory comprised 100 regional
volumes, retaining separate hemispheric measurements,
plus intracranial volume (ICV).
Eight aggregate anatomical measurements were excluded.
Participant identifiers were used only for record
matching and were not included as predictors.

For conventional MRI baselines, regional volumes
were ICV-normalized and log-transformed:
\begin{equation}
x_{i,r}^{\mathrm{vol}}=
\log\!\left(\frac{v_{i,r}}{\mathrm{ICV}_i}\right),
\quad r=1,\ldots,100.
\label{eq:vol_log_icv}
\end{equation}
All volumes were positive in the locked cohort.
Neural fusion instead used 100 raw regional volumes
plus ICV (101 features), standardized within each
training partition.

\noindent\textbf{Segmentation quality control.}
A minimum regional QC score below $0.65$ provisionally
flagged 151 participants (13.0\%). Flagging rates
were 17.2\%, 9.2\%, 6.9\%, 6.2\%, 0.0\%, and 6.2\%
for Siemens 3\,T, GE 3\,T, Siemens 1.5\,T,
Philips 3\,T, GE 1.5\,T, and Other, respectively.
No participants were excluded using this threshold.
These descriptive differences suggest acquisition-associated
variation in segmentation quality but do not establish
segmentation failure or explain predictive performance
differences.

\subsection{Fractal Dimension Estimation}
\label{app:fractal_dimension}

FD descriptors were computed from non-parcellated
SynthSeg label maps. Binary masks underwent one
iteration of morphological closing, followed by
surface extraction (mask XOR eroded mask).
Surfaces with fewer than 100 points were marked
missing; those exceeding 20,000 points were randomly
subsampled without replacement to 20,000.
Subsampling used an unseeded NumPy random generator,
limiting bit-for-bit reproducibility of re-extraction.

FD was estimated using the Grassberger--Procaccia
correlation dimension \citep{grassberger1983measuring}.
For $N$ surface points in voxel-index coordinates
of the 1\,mm isotropic label map,
\begin{equation}
C(r)=\frac{2}{N(N-1)}
\left|\left\{(j,k):\,j<k,\;
\lVert\mathbf{p}_j-\mathbf{p}_k\rVert_2\leq r
\right\}\right|.
\label{eq:correlation_integral}
\end{equation}
Twenty log-spaced radii were evaluated between the
5th percentile and five times the 75th percentile
of nearest-neighbor distances.
FD was estimated as the OLS slope of $\log C(r)$
versus $\log r$. Invalid radius windows, fewer than
five positive $C(r)$ values, or scaling $R^2<0.7$
resulted in missing estimates.

The 33-dimensional FD representation comprised
14 pairs of hemisphere-specific descriptors and
five non-lateralized descriptors
(Table~\ref{tab:fd_inventory}).
Both background and cerebrospinal fluid were
retained. The background label was treated as
an exploratory whole-brain envelope descriptor
rather than a regional anatomical measurement.

\begin{table}[htbp]
\centering
\footnotesize
\caption{\textbf{Complete fractal dimension feature inventory.}
Anatomical labels correspond to the non-parcellated
SynthSeg output used in this study
(FreeSurfer v7.4.1, SynthSeg-robust 2.0).
Feature names follow the convention
\texttt{fd\_label\_<ID>}.}
\label{tab:fd_inventory}
\begin{tabular}{@{}lrrr@{}}
\toprule
\textbf{Anatomical region} &
\textbf{Left ID} &
\textbf{Right ID} &
\textbf{Other ID} \\
\midrule
Cerebral white matter       & 2  & 41 & -- \\
Cerebral cortex             & 3  & 42 & -- \\
Lateral ventricle           & 4  & 43 & -- \\
Inferior lateral ventricle  & 5  & 44 & -- \\
Cerebellar white matter     & 7  & 46 & -- \\
Cerebellar cortex           & 8  & 47 & -- \\
Thalamus                    & 10 & 49 & -- \\
Caudate                     & 11 & 50 & -- \\
Putamen                     & 12 & 51 & -- \\
Pallidum                    & 13 & 52 & -- \\
Hippocampus                 & 17 & 53 & -- \\
Amygdala                    & 18 & 54 & -- \\
Accumbens area              & 26 & 58 & -- \\
Ventral diencephalon        & 28 & 60 & -- \\
\midrule
Background                  & -- & -- & 0  \\
Third ventricle             & -- & -- & 14 \\
Fourth ventricle            & -- & -- & 15 \\
Brainstem                   & -- & -- & 16 \\
Cerebrospinal fluid         & -- & -- & 24 \\
\bottomrule
\end{tabular}
\end{table}

All 33 FD features were complete in the locked
cohort. Neural fusion therefore required only
training-partition standardization, without
FD imputation.

\subsection{Foundation-Model Embedding Extraction}
\label{app:foundation_embeddings}

Five pretrained encoders were applied to the same
T1-weighted scans. Encoder weights remained frozen,
and no PPMI cognitive outcomes were used during
embedding extraction.

\noindent\textbf{Neuro-JEPA}
\citep{huang2026neurojepa}.
Neuro-JEPA-B (122M parameters;
NYUMedML/Neuro-JEPA) used fslreorient2std,
robust FOV cropping, N4 bias correction,
12-DOF FLIRT to MNI152 brain, and SynthStrip.
MONAI tensors of size $96\times108\times96$
were encoded and mean-pooled across tokens
(768 dimensions).

\noindent\textbf{MedicalNet}
\citep{chen2019med3d}.
The 3D ResNet-50 checkpoint
(resnet\_50\_23dataset.pth) used corner-value
bounding-box cropping, nearest-neighbor resizing
to $112^3$, and nonzero intensity standardization.
Layer~4 adaptive average pooling yielded
2048 dimensions.

\noindent\textbf{MedGemma}
\citep{sellergren2025medgemma}.
MedGemma~1.5 4B instruction-tuned
(unsloth/medgemma-1.5-4b-it) used RAS reorientation,
nonzero bounding-box cropping, min--max scaling,
and $896\times896$ axial RGB slices (all slices
up to 85, otherwise 85 equidistant slices;
minimum five). Attention-masked mean pooling
of last-layer hidden states yielded 2560 dimensions.

\noindent\textbf{BrainIAC}
\citep{brainiac2026}.
Backbone-only ViT-B weights
(eugenehp/brainiac, backbone.safetensors)
used N4 correction, 1\,mm isotropic resampling,
rigid NIHPD alignment, HD-BET, trilinear resizing
to $96^3$, and nonzero $Z$-score normalization.
The final-layer first patch token yielded
768 dimensions (no class token).

\noindent\textbf{Neuro-SimCLR}
\citep{kaczmarek2025neurosimclr}.
The epoch-150 3D ResNet-18 checkpoint
(simclr\_3d\_brain\_foundation.tar, release v1.0.0)
used N4 correction, SynthStrip, rigid MNI152
alignment, a SynthSeg mask, WhiteStripe normalization,
$150\times192\times192$ cropping, and masked
$Z$-score normalization. Global average pooling
without the projection head yielded 512 dimensions.

\noindent\textbf{Pretraining overlap.}
Neuro-SimCLR pretraining included PPMI T1-weighted
images (3,124 participants; 5,618 scans)
\citep{kaczmarek2025neurosimclr}.
Overlap with the present cohort cannot be excluded.
Although pretraining was self-supervised, exposure
to PPMI acquisition characteristics may affect
interpretation. Neuro-JEPA was pretrained on
approximately 1.55 million scans from NYU Langone
Health \citep{huang2026neurojepa}.
PPMI participation in MedicalNet, MedGemma, and
BrainIAC pretraining could not be determined.

All five encoders were evaluated in conventional
prediction and scanner audits. Neuro-JEPA and
MedicalNet were fixed before the locked evaluation
campaign for primary neural fusion and Main4.
Alternative encoder combinations are evaluated in
Appendix~\ref{app:encoder_sensitivity}.

\subsection{Fold-Specific Feature Preprocessing}
\label{app:feature_preprocessing}

Feature tables were aligned by participant identifier.
The multimodal input is
\begin{equation}
\mathbf{x}_i=
\left[
\mathbf{x}_i^{\mathrm{clin}},
\mathbf{x}_i^{\mathrm{vol}},
\mathbf{x}_i^{\mathrm{FD}},
\mathbf{x}_i^{\mathrm{FM}}
\right],
\label{eq:multimodal_inputs}
\end{equation}
with neural adapter input dimensions
\begin{equation}
(d_{\mathrm{clin}},d_{\mathrm{vol}},
d_{\mathrm{FD}},d_{\mathrm{FM}})
=(210,101,33,64).
\label{eq:input_dims}
\end{equation}

\noindent\textbf{Training-partition restrictions.}
All transformations were fitted exclusively on the
corresponding training partition and applied unchanged
to validation and test patients. Conventional stacking
refitted preprocessing within each inner fold.
For neural fusion, internal validation splitting
preceded preprocessing, restricting transformation
fitting to the 80\% optimization subset in both
cross-validation and LOSO experiments.
Only clinical features required median imputation;
all MRI feature matrices were complete.

\noindent\textbf{Neural fusion.}
Clinical features, raw SynthSeg volumes plus ICV,
and FD features were standardized.
Neuro-JEPA and MedicalNet embeddings were standardized
and reduced separately to 32 principal components:
\begin{equation}
\mathbf{x}_i^{\mathrm{FM}}=
\left[
\mathrm{PCA}_{32}(\mathbf{e}_i^{\mathrm{JEPA}})
\;\Vert\;
\mathrm{PCA}_{32}(\mathbf{e}_i^{\mathrm{MedNet}})
\right]
\in\mathbb{R}^{64}.
\label{eq:fm_pca}
\end{equation}
Here, $\mathrm{PCA}_{32}$ denotes projection onto
32 principal components fitted to standardized
embeddings from the optimization subset.
Across 15 folds, retained variance was
$89.70\pm0.09\%$ for Neuro-JEPA and
$96.45\pm0.31\%$ for MedicalNet.
Retained variance does not establish preservation
of task-relevant information.
Neither demographic residualization nor
ComBat was applied in default neural fusion.

\noindent\textbf{Neural preprocessing sensitivity.}
Two additional standard gated configurations applied
(i) demographic residualization alone or
(ii) ComBat followed by demographic residualization
to SynthSeg, FD, Neuro-JEPA, and MedicalNet features.
Both retained the original neural standardization
and PCA procedures.

Residualization used age, age squared, sex, and
education. ComBat followed
Appendix~\ref{app:combat}, including within-batch
feature filtering (SD $\leq 10^{-6}$), protected
demographic covariates, stored held-out transformation
parameters, and clipping.
The residualization-only control omitted feature
filtering and clipping.

All transformations were fitted exclusively on
the neural optimization subset.
Clinical preprocessing, architecture, evaluation
partitions, random seeds, optimization, and
checkpoint selection remained unchanged.
These exploratory controls were evaluated under
patient-level CV only.

\noindent\textbf{Conventional late fusion.}
MRI sources underwent demographic residualization
(age, sex, education, age squared), standardization,
PCA (at most 64 components), re-standardization,
and ridge regression.
SynthSeg volumes used Eq.~\ref{eq:vol_log_icv}.
The PCA ceiling was fixed rather than tuned;
ridge regularization was selected using RidgeCV.
When enabled, ComBat preceded residualization.

\noindent\textbf{Early fusion.}
Clinical features were concatenated with residualized
and standardized MRI features. SynthSeg and FD
used no PCA, while Neuro-JEPA and MedicalNet each
used 32 components. Prediction used the clinical
elastic-net and histogram gradient-boosting ensemble.

Conventional and neural pipelines differ in
volume normalization, PCA configuration,
training-subset size, and prediction mechanisms.
The additional neural preprocessing controls
address harmonization and residualization differences
without establishing complete preprocessing parity.
\subsection{Representation Availability and Masking}
\label{app:representation_availability}

All four representation blocks were available before
experimental masking. The binary availability mask
$\mathbf{m}_i\in\{0,1\}^{4}$ corresponds to
$(\mathrm{clin},\mathrm{vol},\mathrm{FD},\mathrm{FM})$,
with the clinical block always available ($m_{i,1}=1$).
Unavailable blocks were zeroed before gating, and
the mask was concatenated into the gate input.
Training-time masking, retrained ablations, and
test-time removal modified block availability
without changing the feature extractors.

\subsection{Complete Clinical Predictor Inventory}
\label{app:clinical_inventory}
Three constant genetic indicators
(\texttt{var\_park7}, \texttt{var\_vps35},
and \texttt{var\_pink1}) were excluded.
An automated feature-inventory check confirmed
the absence of cognitive test variables.
Cognitive fluctuation was also excluded.
Anti-dementia medications were removed before
constructing medication indicators and counts,
and the neurological category of the medical
conditions log was excluded.

\noindent Table~\ref{tab:clinical_inventory} lists all 210 clinical predictors.
Numbers indicate the original feature positions; rows are grouped by predictor category.
BL denotes baseline-window measurements (including laboratory averaging and the NLR construction described in Appendix~B.1); TI denotes time-invariant traits or history; LOG denotes dated clinical logs active during the baseline cognitive assessment month; AV denotes derived availability indicators. The 176-predictor sensitivity analysis excludes LOG features.

\begingroup
\scriptsize
\setlength{\tabcolsep}{3pt}
\renewcommand{\arraystretch}{1.12}
\begin{longtable}{@{}r>{\raggedright\arraybackslash}p{.25\linewidth}>{\raggedright\arraybackslash}p{.34\linewidth}>{\raggedright\arraybackslash}p{.24\linewidth}l@{}}
\caption{\textbf{Complete clinical predictor inventory.} Feature names and PPMI sources follow the experimental feature inventory.}\label{tab:clinical_inventory}\\
\toprule
No. & Feature name & Clinical description & PPMI source & Time \\
\midrule
\endfirsthead
\multicolumn{5}{@{}l}{\textit{Table \thetable\ continued}}\\
\toprule
No. & Feature name & Clinical description & PPMI source & Time \\
\midrule
\endhead
\midrule
\multicolumn{5}{r@{}}{\textit{Continued on next page}}\\
\endfoot
\bottomrule
\endlastfoot
\multicolumn{5}{@{}l}{\textbf{Demographics (3)}}\\*
1 & \texttt{age} & Age in years at the baseline visit & Age at visit & BL\\
2 & \texttt{sex} & Sex of the participant as coded in the PPMI Demographics table (binary) & Demographics & TI\\
3 & \texttt{educ} & Years of education & Socio-Economics & TI\\
\addlinespace[3pt]
\multicolumn{5}{@{}l}{\textbf{MDS-UPDRS Part I (13)}}\\*
4 & \texttt{u1\_\allowbreak{}NP1HALL} & MDS-UPDRS Part I item (examiner rated): Hallucinations and psychosis & MDS-UPDRS Part I (NUPDRS1) & BL\\
5 & \texttt{u1\_\allowbreak{}NP1DPRS} & MDS-UPDRS Part I item (examiner rated): Depressed mood & MDS-UPDRS Part I (NUPDRS1) & BL\\
6 & \texttt{u1\_\allowbreak{}NP1ANXS} & MDS-UPDRS Part I item (examiner rated): Anxious mood & MDS-UPDRS Part I (NUPDRS1) & BL\\
7 & \texttt{u1\_\allowbreak{}NP1APAT} & MDS-UPDRS Part I item (examiner rated): Apathy & MDS-UPDRS Part I (NUPDRS1) & BL\\
8 & \texttt{u1\_\allowbreak{}NP1DDS} & MDS-UPDRS Part I item (examiner rated): Features of dopamine dysregulation syndrome & MDS-UPDRS Part I (NUPDRS1) & BL\\
9 & \texttt{u1q\_\allowbreak{}NP1SLPN} & MDS-UPDRS Part I item (patient questionnaire): Sleep problems at night & MDS-UPDRS Part I Patient Questionnaire (NUPDRS1P) & BL\\
10 & \texttt{u1q\_\allowbreak{}NP1SLPD} & MDS-UPDRS Part I item (patient questionnaire): Daytime sleepiness & MDS-UPDRS Part I Patient Questionnaire (NUPDRS1P) & BL\\
11 & \texttt{u1q\_\allowbreak{}NP1PAIN} & MDS-UPDRS Part I item (patient questionnaire): Pain and other sensations & MDS-UPDRS Part I Patient Questionnaire (NUPDRS1P) & BL\\
12 & \texttt{u1q\_\allowbreak{}NP1URIN} & MDS-UPDRS Part I item (patient questionnaire): Urinary problems & MDS-UPDRS Part I Patient Questionnaire (NUPDRS1P) & BL\\
13 & \texttt{u1q\_\allowbreak{}NP1CNST} & MDS-UPDRS Part I item (patient questionnaire): Constipation problems & MDS-UPDRS Part I Patient Questionnaire (NUPDRS1P) & BL\\
14 & \texttt{u1q\_\allowbreak{}NP1LTHD} & MDS-UPDRS Part I item (patient questionnaire): Lightheadedness on standing & MDS-UPDRS Part I Patient Questionnaire (NUPDRS1P) & BL\\
15 & \texttt{u1q\_\allowbreak{}NP1FATG} & MDS-UPDRS Part I item (patient questionnaire): Fatigue & MDS-UPDRS Part I Patient Questionnaire (NUPDRS1P) & BL\\
55 & \texttt{u1\_\allowbreak{}noncog\_\allowbreak{}total} & Total of the 12 non-cognitive MDS-UPDRS Part I items (5 examiner rated and 7 patient questionnaire) & MDS-UPDRS Part I and Part I Patient Questionnaire & BL\\
\addlinespace[3pt]
\multicolumn{5}{@{}l}{\textbf{Daily function (18)}}\\*
16 & \texttt{u2\_\allowbreak{}NP2SPCH} & MDS-UPDRS Part II item (motor experiences of daily living): Speech & MDS-UPDRS Part II Patient Questionnaire (NUPDRS2P) & BL\\
17 & \texttt{u2\_\allowbreak{}NP2SALV} & MDS-UPDRS Part II item (motor experiences of daily living): Saliva and drooling & MDS-UPDRS Part II Patient Questionnaire (NUPDRS2P) & BL\\
18 & \texttt{u2\_\allowbreak{}NP2SWAL} & MDS-UPDRS Part II item (motor experiences of daily living): Chewing and swallowing & MDS-UPDRS Part II Patient Questionnaire (NUPDRS2P) & BL\\
19 & \texttt{u2\_\allowbreak{}NP2EAT} & MDS-UPDRS Part II item (motor experiences of daily living): Eating tasks & MDS-UPDRS Part II Patient Questionnaire (NUPDRS2P) & BL\\
20 & \texttt{u2\_\allowbreak{}NP2DRES} & MDS-UPDRS Part II item (motor experiences of daily living): Dressing & MDS-UPDRS Part II Patient Questionnaire (NUPDRS2P) & BL\\
21 & \texttt{u2\_\allowbreak{}NP2HYGN} & MDS-UPDRS Part II item (motor experiences of daily living): Hygiene & MDS-UPDRS Part II Patient Questionnaire (NUPDRS2P) & BL\\
22 & \texttt{u2\_\allowbreak{}NP2HWRT} & MDS-UPDRS Part II item (motor experiences of daily living): Handwriting & MDS-UPDRS Part II Patient Questionnaire (NUPDRS2P) & BL\\
23 & \texttt{u2\_\allowbreak{}NP2HOBB} & MDS-UPDRS Part II item (motor experiences of daily living): Doing hobbies and other activities & MDS-UPDRS Part II Patient Questionnaire (NUPDRS2P) & BL\\
24 & \texttt{u2\_\allowbreak{}NP2TURN} & MDS-UPDRS Part II item (motor experiences of daily living): Turning in bed & MDS-UPDRS Part II Patient Questionnaire (NUPDRS2P) & BL\\
25 & \texttt{u2\_\allowbreak{}NP2TRMR} & MDS-UPDRS Part II item (motor experiences of daily living): Tremor & MDS-UPDRS Part II Patient Questionnaire (NUPDRS2P) & BL\\
26 & \texttt{u2\_\allowbreak{}NP2RISE} & MDS-UPDRS Part II item (motor experiences of daily living): Getting out of bed, a car or a deep chair & MDS-UPDRS Part II Patient Questionnaire (NUPDRS2P) & BL\\
27 & \texttt{u2\_\allowbreak{}NP2WALK} & MDS-UPDRS Part II item (motor experiences of daily living): Walking and balance & MDS-UPDRS Part II Patient Questionnaire (NUPDRS2P) & BL\\
28 & \texttt{u2\_\allowbreak{}NP2FREZ} & MDS-UPDRS Part II item (motor experiences of daily living): Freezing & MDS-UPDRS Part II Patient Questionnaire (NUPDRS2P) & BL\\
29 & \texttt{schwab} & Modified Schwab and England activities of daily living scale, overall rating (percent) & Modified Schwab and England ADL (MODSEADL) & BL\\
56 & \texttt{u2\_\allowbreak{}total} & Total of the 13 MDS-UPDRS Part II items & MDS-UPDRS Part II Patient Questionnaire & BL\\
60 & \texttt{pmfq\_\allowbreak{}sum} & Participant Motor Function Questionnaire, number of difficulties endorsed & Participant Motor Function Questionnaire & BL\\
61 & \texttt{neuroqol\_\allowbreak{}lower\_\allowbreak{}sum} & Neuro-QoL lower extremity function (mobility) short form, sum of item scores & Neuro-QoL Lower Extremity Function (Mobility) Short Form & BL\\
62 & \texttt{neuroqol\_\allowbreak{}upper\_\allowbreak{}sum} & Neuro-QoL upper extremity function short form, sum of item scores & Neuro-QoL Upper Extremity Function Short Form & BL\\
\addlinespace[3pt]
\multicolumn{5}{@{}l}{\textbf{Motor examination (8)}}\\*
30 & \texttt{u3\_\allowbreak{}total} & MDS-UPDRS Part III motor examination total score & MDS-UPDRS Part III (NUPDRS3, NUPDRS3TRT) & BL\\
31 & \texttt{nhy} & Hoehn and Yahr stage & MDS-UPDRS Part III (NUPDRS3, NUPDRS3TRT) & BL\\
32 & \texttt{u3\_\allowbreak{}tremor} & Tremor sub-score of MDS-UPDRS Part III (postural, kinetic and rest tremor amplitude items and rest tremor constancy, 10 items) & MDS-UPDRS Part III (NUPDRS3, NUPDRS3TRT) & BL\\
33 & \texttt{u3\_\allowbreak{}rigidity} & Rigidity sub-score of MDS-UPDRS Part III (neck and four limbs, 5 items) & MDS-UPDRS Part III (NUPDRS3, NUPDRS3TRT) & BL\\
34 & \texttt{u3\_\allowbreak{}brady} & Bradykinesia sub-score of MDS-UPDRS Part III (finger tapping, hand movements, pronation and supination, toe tapping, leg agility on both sides, and global spontaneity of movement, 11 items) & MDS-UPDRS Part III (NUPDRS3, NUPDRS3TRT) & BL\\
35 & \texttt{u3\_\allowbreak{}axial} & Axial sub-score of MDS-UPDRS Part III (speech, facial expression, rising from chair, gait, freezing of gait, postural stability, posture, 7 items) & MDS-UPDRS Part III (NUPDRS3, NUPDRS3TRT) & BL\\
36 & \texttt{u3\_\allowbreak{}asym} & Motor asymmetry: absolute difference between the right side and left side MDS-UPDRS Part III item sums & MDS-UPDRS Part III (NUPDRS3, NUPDRS3TRT) & BL\\
37 & \texttt{on\_\allowbreak{}med} & Participant on Parkinson medication or deep brain stimulation at the MDS-UPDRS Part III examination & MDS-UPDRS Part III (NUPDRS3, NUPDRS3TRT) & BL\\
\addlinespace[3pt]
\multicolumn{5}{@{}l}{\textbf{DaTscan (4)}}\\*
38 & \texttt{dat\_\allowbreak{}caudate} & DaTscan striatal binding ratio of the whole caudate, referenced to cerebral white matter & DaTscan quantification, core lab (XI\_DATSCAN\_SBR) & BL\\
39 & \texttt{dat\_\allowbreak{}putamen} & DaTscan striatal binding ratio of the whole putamen, referenced to cerebral white matter & DaTscan quantification, core lab (XI\_DATSCAN\_SBR) & BL\\
40 & \texttt{dat\_\allowbreak{}striatum} & DaTscan striatal binding ratio of the whole striatum, referenced to cerebral white matter & DaTscan quantification, core lab (XI\_DATSCAN\_SBR) & BL\\
41 & \texttt{dat\_\allowbreak{}put\_\allowbreak{}asym} & DaTscan putamen asymmetry & DaTscan quantification, core lab (XI\_DATSCAN\_SBR) & BL\\
\addlinespace[3pt]
\multicolumn{5}{@{}l}{\textbf{Blood tests (14)}}\\*
42 & \texttt{lab\_\allowbreak{}Hemoglobin} & Blood test: Hemoglobin & Blood Chemistry and Hematology (Covance), current and archived tables & BL\\
43 & \texttt{lab\_\allowbreak{}WBC} & Blood test: White blood cell count & Blood Chemistry and Hematology (Covance), current and archived tables & BL\\
44 & \texttt{lab\_\allowbreak{}Platelets} & Blood test: Platelet count & Blood Chemistry and Hematology (Covance), current and archived tables & BL\\
45 & \texttt{lab\_\allowbreak{}Neutrophils} & Blood test: Neutrophil count & Blood Chemistry and Hematology (Covance), current and archived tables & BL\\
46 & \texttt{lab\_\allowbreak{}Lymphocytes} & Blood test: Lymphocyte count & Blood Chemistry and Hematology (Covance), current and archived tables & BL\\
47 & \texttt{lab\_\allowbreak{}Serum\_\allowbreak{}Glucose} & Blood test: Serum glucose & Blood Chemistry and Hematology (Covance), current and archived tables & BL\\
48 & \texttt{lab\_\allowbreak{}Serum\_\allowbreak{}Uric\_\allowbreak{}Acid} & Blood test: Serum uric acid & Blood Chemistry and Hematology (Covance), current and archived tables & BL\\
49 & \texttt{lab\_\allowbreak{}Urea\_\allowbreak{}Nitrogen} & Blood test: Blood urea nitrogen & Blood Chemistry and Hematology (Covance), current and archived tables & BL\\
50 & \texttt{lab\_\allowbreak{}Total\_\allowbreak{}Protein} & Blood test: Total protein & Blood Chemistry and Hematology (Covance), current and archived tables & BL\\
51 & \texttt{lab\_\allowbreak{}Total\_\allowbreak{}Bilirubin} & Blood test: Total bilirubin & Blood Chemistry and Hematology (Covance), current and archived tables & BL\\
52 & \texttt{lab\_\allowbreak{}ALT} & Blood test: Alanine aminotransferase (ALT) & Blood Chemistry and Hematology (Covance), current and archived tables & BL\\
53 & \texttt{lab\_\allowbreak{}Serum\_\allowbreak{}Sodium} & Blood test: Serum sodium & Blood Chemistry and Hematology (Covance), current and archived tables & BL\\
54 & \texttt{lab\_\allowbreak{}Serum\_\allowbreak{}Potassium} & Blood test: Serum potassium & Blood Chemistry and Hematology (Covance), current and archived tables & BL\\
57 & \texttt{lab\_\allowbreak{}nlr} & Neutrophil to lymphocyte ratio & Blood Chemistry and Hematology (Covance) & BL\\
\addlinespace[3pt]
\multicolumn{5}{@{}l}{\textbf{Non-motor scales (24)}}\\*
58 & \texttt{ess\_\allowbreak{}total} & Epworth Sleepiness Scale total score & Epworth Sleepiness Scale (EPWORTH) & BL\\
59 & \texttt{gds\_\allowbreak{}14\_\allowbreak{}items} & Geriatric Depression Scale (short form), total of 14 items, memory item excluded & Geriatric Depression Scale Short Version (GDSSHORT) & BL\\
63 & \texttt{upsit\_\allowbreak{}total} & UPSIT smell identification raw score (University of Pennsylvania Smell Identification Test, 40 items) & PPMI Curated Data Cut (public, 2026-08-10), derived variable & BL\\
64 & \texttt{upsit\_\allowbreak{}percentile} & UPSIT age and sex adjusted percentile & PPMI Curated Data Cut (public, 2026-08-10), derived variable & BL\\
65 & \texttt{rbdsq\_\allowbreak{}total} & REM Sleep Behavior Disorder Screening Questionnaire (RBDSQ) total score & PPMI Curated Data Cut (public, 2026-08-10), derived variable & BL\\
66 & \texttt{stai\_\allowbreak{}state} & State Trait Anxiety Inventory, state sub-score & PPMI Curated Data Cut (public, 2026-08-10), derived variable & BL\\
67 & \texttt{stai\_\allowbreak{}trait} & State Trait Anxiety Inventory, trait sub-score & PPMI Curated Data Cut (public, 2026-08-10), derived variable & BL\\
68 & \texttt{scopa} & SCOPA-AUT autonomic symptoms total score & PPMI Curated Data Cut (public, 2026-08-10), derived variable & BL\\
69 & \texttt{scopa\_\allowbreak{}gi} & SCOPA-AUT gastrointestinal sub-score & PPMI Curated Data Cut (public, 2026-08-10), derived variable & BL\\
70 & \texttt{scopa\_\allowbreak{}ur} & SCOPA-AUT urinary sub-score & PPMI Curated Data Cut (public, 2026-08-10), derived variable & BL\\
71 & \texttt{scopa\_\allowbreak{}cv} & SCOPA-AUT cardiovascular sub-score & PPMI Curated Data Cut (public, 2026-08-10), derived variable & BL\\
72 & \texttt{scopa\_\allowbreak{}therm} & SCOPA-AUT thermoregulatory sub-score & PPMI Curated Data Cut (public, 2026-08-10), derived variable & BL\\
73 & \texttt{scopa\_\allowbreak{}pm} & SCOPA-AUT pupillomotor sub-score & PPMI Curated Data Cut (public, 2026-08-10), derived variable & BL\\
74 & \texttt{scopa\_\allowbreak{}sex} & SCOPA-AUT sexual dysfunction sub-score & PPMI Curated Data Cut (public, 2026-08-10), derived variable & BL\\
75 & \texttt{quip} & QUIP (Questionnaire for Impulsive-Compulsive Disorders in PD) score, number of positive domains & PPMI Curated Data Cut (public, 2026-08-10), derived variable & BL\\
76 & \texttt{quip\_\allowbreak{}any} & Any QUIP impulsive-compulsive disorder present (yes or no) & PPMI Curated Data Cut (public, 2026-08-10), derived variable & BL\\
77 & \texttt{quip\_\allowbreak{}gamble} & QUIP gambling disorder present & PPMI Curated Data Cut (public, 2026-08-10), derived variable & BL\\
78 & \texttt{quip\_\allowbreak{}sex} & QUIP hypersexuality disorder present & PPMI Curated Data Cut (public, 2026-08-10), derived variable & BL\\
79 & \texttt{quip\_\allowbreak{}buy} & QUIP compulsive buying disorder present & PPMI Curated Data Cut (public, 2026-08-10), derived variable & BL\\
80 & \texttt{quip\_\allowbreak{}eat} & QUIP binge eating disorder present & PPMI Curated Data Cut (public, 2026-08-10), derived variable & BL\\
81 & \texttt{quip\_\allowbreak{}hobby} & QUIP hobbyism present & PPMI Curated Data Cut (public, 2026-08-10), derived variable & BL\\
82 & \texttt{quip\_\allowbreak{}pund} & QUIP punding present & PPMI Curated Data Cut (public, 2026-08-10), derived variable & BL\\
83 & \texttt{quip\_\allowbreak{}walk} & QUIP walkabout (aimless walking or driving) present & PPMI Curated Data Cut (public, 2026-08-10), derived variable & BL\\
86 & \texttt{stai\_\allowbreak{}total} & State Trait Anxiety Inventory total (state plus trait sub-scores) & PPMI Curated Data Cut (public, 2026-08-10), derived variable & BL\\
\addlinespace[3pt]
\multicolumn{5}{@{}l}{\textbf{Medications (18)}}\\*
87 & \texttt{log\_\allowbreak{}ledd\_\allowbreak{}total} & Levodopa equivalent daily dose active at the baseline test month (log scale) & LEDD Concomitant Medication Log (LEDDLOG) & LOG\\
88 & \texttt{med\_\allowbreak{}anticholinergic} & Taking a medication of this class at the baseline test month: anticholinergic & Concomitant Medication Log (CONMED) & LOG\\
89 & \texttt{med\_\allowbreak{}benzodiazepine} & Taking a medication of this class at the baseline test month: benzodiazepine & Concomitant Medication Log (CONMED) & LOG\\
90 & \texttt{med\_\allowbreak{}z\_\allowbreak{}drug\_\allowbreak{}or\_\allowbreak{}sleep\_\allowbreak{}aid} & Taking a medication of this class at the baseline test month: z drug or sleep aid & Concomitant Medication Log (CONMED) & LOG\\
91 & \texttt{med\_\allowbreak{}antidepressant} & Taking a medication of this class at the baseline test month: antidepressant & Concomitant Medication Log (CONMED) & LOG\\
92 & \texttt{med\_\allowbreak{}antipsychotic} & Taking a medication of this class at the baseline test month: antipsychotic & Concomitant Medication Log (CONMED) & LOG\\
93 & \texttt{med\_\allowbreak{}statin} & Taking a medication of this class at the baseline test month: statin & Concomitant Medication Log (CONMED) & LOG\\
94 & \texttt{med\_\allowbreak{}antihypertensive} & Taking a medication of this class at the baseline test month: antihypertensive & Concomitant Medication Log (CONMED) & LOG\\
95 & \texttt{med\_\allowbreak{}antidiabetic} & Taking a medication of this class at the baseline test month: antidiabetic & Concomitant Medication Log (CONMED) & LOG\\
96 & \texttt{med\_\allowbreak{}thyroid\_\allowbreak{}hormone} & Taking a medication of this class at the baseline test month: thyroid hormone & Concomitant Medication Log (CONMED) & LOG\\
97 & \texttt{med\_\allowbreak{}gabapentinoid\_\allowbreak{}or\_\allowbreak{}antiepileptic} & Taking a medication of this class at the baseline test month: gabapentinoid or antiepileptic & Concomitant Medication Log (CONMED) & LOG\\
98 & \texttt{med\_\allowbreak{}opioid} & Taking a medication of this class at the baseline test month: opioid & Concomitant Medication Log (CONMED) & LOG\\
99 & \texttt{med\_\allowbreak{}melatonin} & Taking a medication of this class at the baseline test month: melatonin & Concomitant Medication Log (CONMED) & LOG\\
100 & \texttt{med\_\allowbreak{}ppi} & Taking a medication of this class at the baseline test month: ppi & Concomitant Medication Log (CONMED) & LOG\\
101 & \texttt{med\_\allowbreak{}aspirin\_\allowbreak{}or\_\allowbreak{}nsaid} & Taking a medication of this class at the baseline test month: aspirin or nsaid & Concomitant Medication Log (CONMED) & LOG\\
102 & \texttt{med\_\allowbreak{}alpha\_\allowbreak{}blocker\_\allowbreak{}bph} & Taking a medication of this class at the baseline test month: alpha blocker bph & Concomitant Medication Log (CONMED) & LOG\\
103 & \texttt{med\_\allowbreak{}vitamin\_\allowbreak{}supplement} & Taking a medication of this class at the baseline test month: vitamin supplement & Concomitant Medication Log (CONMED) & LOG\\
104 & \texttt{med\_\allowbreak{}n\_\allowbreak{}total} & Number of concomitant medication entries active at the baseline test month & Concomitant Medication Log (CONMED) & LOG\\
\addlinespace[3pt]
\multicolumn{5}{@{}l}{\textbf{Clinical history (67)}}\\*
84 & \texttt{cur\_\allowbreak{}pigd} & PIGD score (postural instability and gait difficulty), OFF or untreated state & PPMI Curated Data Cut (public, 2026-08-10), derived variable & BL\\
85 & \texttt{cur\_\allowbreak{}td\_\allowbreak{}pigd} & Tremor dominant versus PIGD classification (two categories), OFF or untreated state & PPMI Curated Data Cut (public, 2026-08-10), derived variable & BL\\
105 & \texttt{mh\_\allowbreak{}n\_\allowbreak{}derm} & Number of active dermatological medical conditions at the baseline test month & Medical Conditions Log (MHXGEN) & LOG\\
106 & \texttt{mh\_\allowbreak{}n\_\allowbreak{}eye} & Number of active eye medical conditions at the baseline test month & Medical Conditions Log (MHXGEN) & LOG\\
107 & \texttt{mh\_\allowbreak{}n\_\allowbreak{}ent} & Number of active ear, nose and throat medical conditions at the baseline test month & Medical Conditions Log (MHXGEN) & LOG\\
108 & \texttt{mh\_\allowbreak{}n\_\allowbreak{}pulm} & Number of active pulmonary medical conditions at the baseline test month & Medical Conditions Log (MHXGEN) & LOG\\
109 & \texttt{mh\_\allowbreak{}n\_\allowbreak{}cardio} & Number of active cardiovascular medical conditions at the baseline test month & Medical Conditions Log (MHXGEN) & LOG\\
110 & \texttt{mh\_\allowbreak{}n\_\allowbreak{}gi} & Number of active gastrointestinal medical conditions at the baseline test month & Medical Conditions Log (MHXGEN) & LOG\\
111 & \texttt{mh\_\allowbreak{}n\_\allowbreak{}hepato} & Number of active hepatobiliary medical conditions at the baseline test month & Medical Conditions Log (MHXGEN) & LOG\\
112 & \texttt{mh\_\allowbreak{}n\_\allowbreak{}renal} & Number of active renal medical conditions at the baseline test month & Medical Conditions Log (MHXGEN) & LOG\\
113 & \texttt{mh\_\allowbreak{}n\_\allowbreak{}gu\_\allowbreak{}gyn} & Number of active genitourinary and gynecological medical conditions at the baseline test month & Medical Conditions Log (MHXGEN) & LOG\\
114 & \texttt{mh\_\allowbreak{}n\_\allowbreak{}msk} & Number of active musculoskeletal medical conditions at the baseline test month & Medical Conditions Log (MHXGEN) & LOG\\
115 & \texttt{mh\_\allowbreak{}n\_\allowbreak{}endocrine} & Number of active endocrine medical conditions at the baseline test month & Medical Conditions Log (MHXGEN) & LOG\\
116 & \texttt{mh\_\allowbreak{}n\_\allowbreak{}hemato} & Number of active hematological medical conditions at the baseline test month & Medical Conditions Log (MHXGEN) & LOG\\
117 & \texttt{mh\_\allowbreak{}n\_\allowbreak{}psych} & Number of active psychiatric medical conditions at the baseline test month & Medical Conditions Log (MHXGEN) & LOG\\
118 & \texttt{mh\_\allowbreak{}n\_\allowbreak{}allergy} & Number of active allergy and immunology medical conditions at the baseline test month & Medical Conditions Log (MHXGEN) & LOG\\
119 & \texttt{mh\_\allowbreak{}n\_\allowbreak{}other} & Number of active other medical conditions at the baseline test month & Medical Conditions Log (MHXGEN) & LOG\\
120 & \texttt{mh\_\allowbreak{}n\_\allowbreak{}total} & Number of medical conditions active at the baseline test month, all body systems except neurological & Medical Conditions Log (MHXGEN) & LOG\\
121 & \texttt{vit\_\allowbreak{}bmi} & Body mass index & Vital Signs (VITAL) & BL\\
122 & \texttt{vit\_\allowbreak{}sys\_\allowbreak{}supine} & Systolic blood pressure, supine (mmHg) & Vital Signs (VITAL) & BL\\
123 & \texttt{vit\_\allowbreak{}dia\_\allowbreak{}supine} & Diastolic blood pressure, supine (mmHg) & Vital Signs (VITAL) & BL\\
124 & \texttt{vit\_\allowbreak{}hr\_\allowbreak{}supine} & Heart rate, supine (bpm) & Vital Signs (VITAL) & BL\\
125 & \texttt{vit\_\allowbreak{}sys\_\allowbreak{}drop\_\allowbreak{}standing} & Drop in systolic blood pressure from supine to standing (mmHg) & Vital Signs (VITAL) & BL\\
126 & \texttt{vit\_\allowbreak{}dia\_\allowbreak{}drop\_\allowbreak{}standing} & Drop in diastolic blood pressure from supine to standing (mmHg) & Vital Signs (VITAL) & BL\\
127 & \texttt{vit\_\allowbreak{}hr\_\allowbreak{}rise\_\allowbreak{}standing} & Rise in heart rate from supine to standing (bpm) & Vital Signs (VITAL) & BL\\
128 & \texttt{vit\_\allowbreak{}pulse\_\allowbreak{}pressure} & Pulse pressure, supine (mmHg) & Vital Signs (VITAL) & BL\\
129 & \texttt{vit\_\allowbreak{}height\_\allowbreak{}cm} & Height (cm) & Vital Signs (VITAL) & BL\\
130 & \texttt{pe\_\allowbreak{}n\_\allowbreak{}abnormal} & Number of body systems marked abnormal on the general physical exam & General Physical Exam (GENPHYEX) & BL\\
131 & \texttt{pe\_\allowbreak{}abn\_\allowbreak{}cardiovascular} & General physical exam abnormal finding, cardiovascular (including peripheral vascular) & General Physical Exam (GENPHYEX) & BL\\
132 & \texttt{pe\_\allowbreak{}abn\_\allowbreak{}lungs} & General physical exam abnormal finding, lungs & General Physical Exam (GENPHYEX) & BL\\
133 & \texttt{pe\_\allowbreak{}abn\_\allowbreak{}neurological} & General physical exam abnormal finding, neurological & General Physical Exam (GENPHYEX) & BL\\
134 & \texttt{pe\_\allowbreak{}abn\_\allowbreak{}eyes} & General physical exam abnormal finding, eyes & General Physical Exam (GENPHYEX) & BL\\
135 & \texttt{pe\_\allowbreak{}abn\_\allowbreak{}ent} & General physical exam abnormal finding, ears/nose/throat & General Physical Exam (GENPHYEX) & BL\\
136 & \texttt{pe\_\allowbreak{}abn\_\allowbreak{}abdomen} & General physical exam abnormal finding, abdomen & General Physical Exam (GENPHYEX) & BL\\
137 & \texttt{pe\_\allowbreak{}abn\_\allowbreak{}skin} & General physical exam abnormal finding, skin & General Physical Exam (GENPHYEX) & BL\\
138 & \texttt{neuro\_\allowbreak{}exam\_\allowbreak{}n\_\allowbreak{}abnormal} & Number of abnormal findings on the neurological exam (motor, coordination, sensory, reflexes, plantar responses, gait, cranial nerves) & Neurological Exam (PENEURO) & BL\\
139 & \texttt{feat\_\allowbreak{}bradykinesia} & Bradykinesia present and typical for parkinsonism & Features of Parkinsonism (FEATPD) & BL\\
140 & \texttt{feat\_\allowbreak{}postural\_\allowbreak{}instability} & Postural disturbance present and typical for parkinsonism & Features of Parkinsonism (FEATPD) & BL\\
141 & \texttt{feat\_\allowbreak{}rigidity} & Rigidity present and typical for parkinsonism & Features of Parkinsonism (FEATPD) & BL\\
142 & \texttt{feat\_\allowbreak{}tremor} & Rest tremor present and typical for parkinsonism & Features of Parkinsonism (FEATPD) & BL\\
143 & \texttt{oclin\_\allowbreak{}n\_\allowbreak{}features\_\allowbreak{}present} & Number of other clinical features of PD present (cognitive fluctuation excluded) & Other Clinical Features of PD (OTHFEATPD) & BL\\
144 & \texttt{oclin\_\allowbreak{}delhal} & Other clinical feature of PD present: Systematized delusions or visual hallucinations unrelated to medications & Other Clinical Features of PD (OTHFEATPD) & BL\\
145 & \texttt{oclin\_\allowbreak{}depres} & Other clinical feature of PD present: Depression & Other Clinical Features of PD (OTHFEATPD) & BL\\
146 & \texttt{oclin\_\allowbreak{}anxity} & Other clinical feature of PD present: Anxiety & Other Clinical Features of PD (OTHFEATPD) & BL\\
147 & \texttt{oclin\_\allowbreak{}apathy} & Other clinical feature of PD present: Apathy & Other Clinical Features of PD (OTHFEATPD) & BL\\
148 & \texttt{oclin\_\allowbreak{}dimolf} & Other clinical feature of PD present: Diminished olfaction & Other Clinical Features of PD (OTHFEATPD) & BL\\
149 & \texttt{oclin\_\allowbreak{}bwldys} & Other clinical feature of PD present: Bowel dysfunction & Other Clinical Features of PD (OTHFEATPD) & BL\\
150 & \texttt{oclin\_\allowbreak{}urndys} & Other clinical feature of PD present: Urinary dysfunction & Other Clinical Features of PD (OTHFEATPD) & BL\\
151 & \texttt{oclin\_\allowbreak{}poshyp} & Other clinical feature of PD present: Postural hypotension & Other Clinical Features of PD (OTHFEATPD) & BL\\
152 & \texttt{oclin\_\allowbreak{}sexdys} & Other clinical feature of PD present: Sexual dysfunction & Other Clinical Features of PD (OTHFEATPD) & BL\\
153 & \texttt{oclin\_\allowbreak{}sugrbd} & Other clinical feature of PD present: Dream enactment suggestive of REM sleep behavior disorder & Other Clinical Features of PD (OTHFEATPD) & BL\\
154 & \texttt{oclin\_\allowbreak{}shgait} & Other clinical feature of PD present: Shuffling gait & Other Clinical Features of PD (OTHFEATPD) & BL\\
155 & \texttt{oclin\_\allowbreak{}wdgait} & Other clinical feature of PD present: Wide based gait or cerebellar features & Other Clinical Features of PD (OTHFEATPD) & BL\\
156 & \texttt{oclin\_\allowbreak{}dysphg} & Other clinical feature of PD present: Dysphagia & Other Clinical Features of PD (OTHFEATPD) & BL\\
157 & \texttt{oclin\_\allowbreak{}dysart} & Other clinical feature of PD present: Dysarthria & Other Clinical Features of PD (OTHFEATPD) & BL\\
158 & \texttt{oclin\_\allowbreak{}nolevo} & Other clinical feature of PD present: Little or no response to levodopa & Other Clinical Features of PD (OTHFEATPD) & BL\\
159 & \texttt{freezing\_\allowbreak{}past\_\allowbreak{}week} & Currently experiencing freezing of gait (past week) & Determination of Freezing and Falls (DTRMFALL) & BL\\
160 & \texttt{falls\_\allowbreak{}past\_\allowbreak{}week} & Currently experiencing falls not related to freezing (past week) & Determination of Freezing and Falls (DTRMFALL) & BL\\
161 & \texttt{freezing\_\allowbreak{}past\_\allowbreak{}12m} & Freezing of gait in the past 12 months & Determination of Freezing and Falls (DTRMFALL) & BL\\
162 & \texttt{falls\_\allowbreak{}past\_\allowbreak{}12m} & Falls not related to freezing in the past 12 months & Determination of Freezing and Falls (DTRMFALL) & BL\\
163 & \texttt{hist\_\allowbreak{}symptom\_\allowbreak{}duration\_\allowbreak{}years} & Years from first symptom to enrollment & PD Diagnosis History (PDDXHIST) & TI\\
164 & \texttt{hist\_\allowbreak{}dx\_\allowbreak{}duration\_\allowbreak{}years} & Years from PD diagnosis to enrollment & PD Diagnosis History (PDDXHIST) & TI\\
165 & \texttt{hist\_\allowbreak{}onset\_\allowbreak{}to\_\allowbreak{}dx\_\allowbreak{}years} & Years from first symptom to PD diagnosis & PD Diagnosis History (PDDXHIST) & TI\\
166 & \texttt{hist\_\allowbreak{}onset\_\allowbreak{}tremor} & Resting tremor present at diagnosis & PD Diagnosis History (PDDXHIST) & TI\\
167 & \texttt{hist\_\allowbreak{}onset\_\allowbreak{}rigidity} & Rigidity present at diagnosis & PD Diagnosis History (PDDXHIST) & TI\\
168 & \texttt{hist\_\allowbreak{}onset\_\allowbreak{}bradykinesia} & Bradykinesia present at diagnosis & PD Diagnosis History (PDDXHIST) & TI\\
169 & \texttt{hist\_\allowbreak{}onset\_\allowbreak{}postural} & Postural instability present at diagnosis & PD Diagnosis History (PDDXHIST) & TI\\
\addlinespace[3pt]
\multicolumn{5}{@{}l}{\textbf{Genetics and family history (37)}}\\*
170 & \texttt{apoe\_\allowbreak{}e4\_\allowbreak{}copies} & Number of APOE epsilon 4 alleles (0 to 2) & Genetic Consensus (iu\_genetic\_consensus) & TI\\
171 & \texttt{apoe\_\allowbreak{}e2\_\allowbreak{}copies} & Number of APOE epsilon 2 alleles (0 to 2) & Genetic Consensus (iu\_genetic\_consensus) & TI\\
172 & \texttt{var\_\allowbreak{}lrrk2} & Carrier of a reported LRRK2 variant & Genetic Consensus (iu\_genetic\_consensus) & TI\\
173 & \texttt{var\_\allowbreak{}gba} & Carrier of a reported GBA variant & Genetic Consensus (iu\_genetic\_consensus) & TI\\
174 & \texttt{var\_\allowbreak{}snca} & Carrier of a reported SNCA variant & Genetic Consensus (iu\_genetic\_consensus) & TI\\
175 & \texttt{var\_\allowbreak{}prkn} & Carrier of a reported PRKN variant & Genetic Consensus (iu\_genetic\_consensus) & TI\\
176 & \texttt{var\_\allowbreak{}lrrk2\_\allowbreak{}g2019s} & Carrier of the LRRK2 G2019S variant & Genetic Consensus (iu\_genetic\_consensus) & TI\\
177 & \texttt{var\_\allowbreak{}gba\_\allowbreak{}n409s} & Carrier of the GBA N409S variant & Genetic Consensus (iu\_genetic\_consensus) & TI\\
178 & \texttt{var\_\allowbreak{}gba\_\allowbreak{}severe} & Carrier of a severe GBA variant & Genetic Consensus (iu\_genetic\_consensus) & TI\\
179 & \texttt{var\_\allowbreak{}pathogenic\_\allowbreak{}count} & Count of pathogenic variants detected across all reviewed genes & Genetic Consensus (iu\_genetic\_consensus) & TI\\
180 & \texttt{prs\_\allowbreak{}gp2\_\allowbreak{}proxy\_\allowbreak{}pgs} & Polygenic risk score from 157 SNPs from Leonard and GP2, with proxy SNPs & Polygenic Risk Scores (Risk\_SNP\_PGS) & TI\\
181 & \texttt{prs\_\allowbreak{}gp2\_\allowbreak{}pgs} & Polygenic risk score from 157 SNPs from Leonard and GP2 & Polygenic Risk Scores (Risk\_SNP\_PGS) & TI\\
182 & \texttt{prs\_\allowbreak{}meta5\_\allowbreak{}pgs} & Polygenic risk score from 88 SNPs from Nalls et al. 2019 & Polygenic Risk Scores (Risk\_SNP\_PGS) & TI\\
183 & \texttt{prs\_\allowbreak{}meta5\_\allowbreak{}excl\_\allowbreak{}lrrk2\_\allowbreak{}gba\_\allowbreak{}pgs} & Polygenic risk score from 83 SNPs from Nalls et al. 2019, excluding LRRK2 and GBA & Polygenic Risk Scores (Risk\_SNP\_PGS) & TI\\
184 & \texttt{prs\_\allowbreak{}meta5\_\allowbreak{}proxy\_\allowbreak{}pgs} & Polygenic risk score from 88 SNPs from Nalls et al. 2019, with proxy SNPs & Polygenic Risk Scores (Risk\_SNP\_PGS) & TI\\
185 & \texttt{prs\_\allowbreak{}meta5\_\allowbreak{}proxy\_\allowbreak{}excl\_\allowbreak{}lrrk2\_\allowbreak{}gba\_\allowbreak{}pgs} & Polygenic risk score from 83 SNPs from Nalls et al. 2019, with proxy SNPs, excluding LRRK2 and GBA & Polygenic Risk Scores (Risk\_SNP\_PGS) & TI\\
186 & \texttt{prs9001\_\allowbreak{}prs88} & Polygenic risk score PRS88 from the PPMI Project 9001 genetic file (score name as supplied by PPMI) & PPMI Project 9001 genetic PRS file & TI\\
187 & \texttt{prs9001\_\allowbreak{}prs83} & Polygenic risk score PRS83 from the PPMI Project 9001 genetic file (score name as supplied by PPMI) & PPMI Project 9001 genetic PRS file & TI\\
188 & \texttt{prs9001\_\allowbreak{}prsp90} & Polygenic risk score PRSP90 from the PPMI Project 9001 genetic file (score name as supplied by PPMI) & PPMI Project 9001 genetic PRS file & TI\\
189 & \texttt{prs9001\_\allowbreak{}prsp88} & Polygenic risk score PRSP88 from the PPMI Project 9001 genetic file (score name as supplied by PPMI) & PPMI Project 9001 genetic PRS file & TI\\
190 & \texttt{prs9001\_\allowbreak{}prsp87} & Polygenic risk score PRSP87 from the PPMI Project 9001 genetic file (score name as supplied by PPMI) & PPMI Project 9001 genetic PRS file & TI\\
191 & \texttt{prs9001\_\allowbreak{}prsp85} & Polygenic risk score PRSP85 from the PPMI Project 9001 genetic file (score name as supplied by PPMI) & PPMI Project 9001 genetic PRS file & TI\\
192 & \texttt{gen\_\allowbreak{}pc1} & Genetic principal component 1 (ancestry) & PPMI Project 9001 genetic PRS file & TI\\
193 & \texttt{gen\_\allowbreak{}pc2} & Genetic principal component 2 (ancestry) & PPMI Project 9001 genetic PRS file & TI\\
194 & \texttt{gen\_\allowbreak{}pc3} & Genetic principal component 3 (ancestry) & PPMI Project 9001 genetic PRS file & TI\\
195 & \texttt{gen\_\allowbreak{}pc4} & Genetic principal component 4 (ancestry) & PPMI Project 9001 genetic PRS file & TI\\
196 & \texttt{gen\_\allowbreak{}pc5} & Genetic principal component 5 (ancestry) & PPMI Project 9001 genetic PRS file & TI\\
197 & \texttt{gen\_\allowbreak{}pc6} & Genetic principal component 6 (ancestry) & PPMI Project 9001 genetic PRS file & TI\\
198 & \texttt{gen\_\allowbreak{}pc7} & Genetic principal component 7 (ancestry) & PPMI Project 9001 genetic PRS file & TI\\
199 & \texttt{gen\_\allowbreak{}pc8} & Genetic principal component 8 (ancestry) & PPMI Project 9001 genetic PRS file & TI\\
200 & \texttt{gen\_\allowbreak{}pc9} & Genetic principal component 9 (ancestry) & PPMI Project 9001 genetic PRS file & TI\\
201 & \texttt{gen\_\allowbreak{}pc10} & Genetic principal component 10 (ancestry) & PPMI Project 9001 genetic PRS file & TI\\
202 & \texttt{gen\_\allowbreak{}pop\_\allowbreak{}eur} & Inferred genetic ancestry population is European & PPMI Project 9001 genetic PRS file & TI\\
203 & \texttt{fam\_\allowbreak{}any\_\allowbreak{}pd} & Any family history of Parkinson's disease or parkinsonism & Family History of PD (FAMHXPD) & TI\\
204 & \texttt{fam\_\allowbreak{}first\_\allowbreak{}degree\_\allowbreak{}pd\_\allowbreak{}count} & Number of first degree relatives with PD or parkinsonism & Family History of PD (FAMHXPD) & TI\\
205 & \texttt{fam\_\allowbreak{}second\_\allowbreak{}degree\_\allowbreak{}pd\_\allowbreak{}count} & Number of second degree relatives with PD or parkinsonism & Family History of PD (FAMHXPD) & TI\\
206 & \texttt{fam\_\allowbreak{}parent\_\allowbreak{}pd} & Biological mother or father with PD or parkinsonism & Family History of PD (FAMHXPD) & TI\\
\addlinespace[3pt]
\multicolumn{5}{@{}l}{\textbf{Availability indicators (4)}}\\*
207 & \texttt{has\_\allowbreak{}dat} & Availability indicator: 1 if any DaTscan value is available (dat\_ columns) & Derived from the other predictors (no PPMI variable) & AV\\
208 & \texttt{has\_\allowbreak{}labs} & Availability indicator: 1 if any blood test value is available (lab\_ columns) & Derived from the other predictors (no PPMI variable) & AV\\
209 & \texttt{has\_\allowbreak{}genetics} & Availability indicator: 1 if any polygenic risk or genetic principal component value is available & Derived from the other predictors (no PPMI variable) & AV\\
210 & \texttt{has\_\allowbreak{}apoe\_\allowbreak{}variants} & Availability indicator: 1 if APOE or LRRK2 genotype information is available & Derived from the other predictors (no PPMI variable) & AV\\
\addlinespace[3pt]
\end{longtable}
\endgroup

\section{Model Implementation and Reproducibility}
\label{app:implementation}

\subsection{Multimodal Fusion Architecture}
\label{app:fusion_architecture}

\noindent\textbf{Modality adapters.}
Each input block is mapped to a 32-dimensional
latent representation:
\begin{equation}
\mathbf{z}_i^{(k)}
=
g_k(\mathbf{x}_i^{(k)})
\in\mathbb{R}^{32},
\quad k=1,\ldots,4.
\label{eq:adapters}
\end{equation}
Adapter widths (input, hidden, output) are
$(210,64,32)$, $(101,64,32)$, $(33,32,32)$,
and $(64,64,32)$ for clinical, SynthSeg, FD,
and foundation-model representations, respectively.
Each layer uses a linear transformation followed
by ReLU and dropout ($p=0.1$).

\noindent\textbf{Mask-aware gating.}
The gate input concatenates masked adapter outputs
and the availability mask:
\begin{equation}
\mathbf{u}_i=
\left[
m_{i,1}\mathbf{z}_i^{(1)}
\Vert\cdots\Vert
m_{i,4}\mathbf{z}_i^{(4)}
\Vert\mathbf{m}_i
\right]
\in\mathbb{R}^{132}.
\label{eq:gate_input}
\end{equation}
The gate uses widths $(132,32,4)$ and masked
softmax to compute the fusion weights
(Eq.~\ref{eq:gated_fusion}).
The regression head uses widths $(32,16,1)$
with no final activation.

\noindent\textbf{Scanner-adversarial branch.}
The scanner classifier receives the concatenated
imaging adapter outputs:
\begin{equation}
\mathbf{v}_i=
\left[
\mathbf{z}_i^{(2)}
\Vert\mathbf{z}_i^{(3)}
\Vert\mathbf{z}_i^{(4)}
\right]
\in\mathbb{R}^{96}.
\label{eq:imaging_latent}
\end{equation}
Gradient reversal precedes a classifier with widths
$(96,32,K)$, where $K=6$ for patient-level CV
and $K=5$ for LOSO after remapping training labels.
Scanner loss does not update the clinical adapter
or gating network. Scanner labels are not required
at inference.

The gate, regressor, and scanner classifier use
linear, ReLU, and dropout ($p=0.1$) hidden layers
followed by linear output layers.
Full RAMF contains approximately
$4.08\times10^{4}$ trainable parameters.

\subsection{Training Objectives and Optimization}
\label{app:training_optimization}

\noindent\textbf{Cognition and masking.}
The cognition objective uses full-input MSE.
When masking is enabled, full-input and masked
MSE terms are summed with equal unit weights.
The number of removed MRI blocks is sampled
independently per patient with probabilities
$(0.7,0.2,0.1)$ for dropping one, two, or three
blocks, respectively. Specific blocks are sampled
uniformly without replacement from the MRI blocks
available under the current ablation mask.
Masked predictions reuse the adapter outputs.

\noindent\textbf{Prediction consistency.}
Consistency-enabled variants additionally optimize
\begin{equation}
\mathcal{L}_{\mathrm{con}}=
\mathrm{MSE}\!\left(
\widehat{y}_i^{\mathrm{m}},
\mathrm{sg}(\widehat{y}_i)
\right),
\label{eq:consistency}
\end{equation}
where $\mathrm{sg}$ denotes stop-gradient.
The consistency coefficient is $\lambda_c=0.01$
($\lambda_c=0$ for masking-only).

\noindent\textbf{Scanner-adversarial objective.}
Scanner cross-entropy is unscaled; $\lambda_s$
acts exclusively through gradient reversal
(identity forward pass, gradient multiplier
$-\lambda_s$ on the imaging side).
The default schedule disables the adversary
for 20 epochs, followed by a 30-epoch linear
ramp to $\lambda_{s,\max}=0.1$, held constant
thereafter. Scanner loss is neither computed nor
backpropagated when $\lambda_s=0$.
The combined objective follows
Eq.~\ref{eq:total_loss}.

\noindent\textbf{Optimization.}
All neural configurations use AdamW
(learning rate $10^{-3}$, weight decay $10^{-4}$),
batch size 64, at most 200 epochs, and
early-stopping patience 20.

\noindent\textbf{Validation and random seeds.}
Within each outer training partition, 20\% of
patients are reserved for validation using a
deterministic permutation with seed
$2026+1000\cdot\mathrm{repeat}+\mathrm{fold}$
(zero-based indices, no additional stratification).
Preprocessing is fitted on the remaining 80\%.
Initialization, minibatch ordering, and masking
use seed $2026+17\cdot\mathrm{repeat}+\mathrm{fold}$.
For LOSO, validation splitting uses seed
$2026+1000k$, where $k$ indexes held-out groups
alphabetically from zero; training uses seed 2026.

\noindent\textbf{Checkpoint selection.}
Selection monitors validation cognitive MSE,
requiring improvement greater than $10^{-8}$;
ties retain the earlier checkpoint.
For adversarial configurations, checkpoint
eligibility and early stopping begin when the
GRL coefficient reaches its maximum (epoch 50
under the default schedule).
Matched non-adversarial controls use the same
early-stopping procedure with a minimum eligible
checkpoint epoch replacing the GRL condition.
Outer test patients and held-out acquisition
groups are reserved exclusively for evaluation.

\subsection{Adversarial Scheduling and Sensitivity Analysis}
\label{app:adversarial_sensitivity}

Short-ramp adversarial configurations used five
GRL-disabled epochs and a five-epoch linear ramp,
with checkpoints eligible from epoch~10.
Maximum reversal coefficients of $0.001$, $0.01$,
and $0.05$ yielded OOF $R^2$ values of $-0.065$,
$-0.064$, and $-0.065$, respectively, with mean
validation MSE of $0.415$ (rounded) for all three.
The coefficient $0.05$ achieved the lowest
unrounded mean validation MSE across the 15 folds.
These configurations are exploratory sensitivity
settings rather than nested-tuned models.

Matched non-adversarial controls imposed minimum
checkpoint epochs of 10 and 50, corresponding to
the short-ramp and default schedules, respectively.
Mean validation MSE was $0.356$, $0.413$, and
$0.425$ for standard gated fusion, gated min10,
and gated min50, respectively.
Corresponding OOF results appear in
Table~\ref{tab:duration_lambda}.

\subsection{Baseline Model Specifications}
\label{app:baseline_models}

\noindent\textbf{Clinical-only prediction.}
Predictions average elastic-net and histogram
gradient-boosting (HGB) regression outputs using
the 210 clinical predictors. Both learners use
training-partition median imputation and
standardization. HGB uses learning rate $0.03$,
maximum depth 3, 200 iterations, minimum leaf
size 40, and $\ell_2$ regularization of 2.

\noindent\textbf{Individual MRI learners and early fusion.}
Each of the seven MRI sources is modeled using
ridge regression following
Appendix~\ref{app:feature_preprocessing}.
An MRI W-score baseline was not evaluated.
Early fusion concatenates clinical features with
transformed SynthSeg, FD, Neuro-JEPA, and MedicalNet
features and applies the clinical ensemble.

\noindent\textbf{Late fusion.}
Stacking uses least-squares regression with an
intercept and non-negative coefficients
(scikit-learn LinearRegression(positive=True)
\citep{pedregosa2011sklearn}), following
\citet{breiman1996stacked}.
Weights are neither regularized nor constrained
to sum to one.
Stacking inputs are inner three-fold out-of-fold
predictions generated using shuffled KFold with
seed $2026+f$ for outer fold $f$.

The five prespecified stacks combine clinical
predictions with (1) SynthSeg, (2) FD,
(3) SynthSeg and FD (anatomy),
(4) SynthSeg, FD, Neuro-JEPA, and MedicalNet
(Main4), or (5) all seven MRI sources.
Additional single-encoder stacks assess individual
embedding utility.

All primary models share participant identifiers
and outer evaluation partitions.
Conventional and neural fusion differ in
preprocessing and representation aggregation
(Appendix~\ref{app:feature_preprocessing}).

\subsection{Hyperparameter Selection}
\label{app:hyperparameter_selection}

Elastic net \citep{zou2005regularization} selects
regularization parameters using unshuffled
three-fold CV and MSE over 15 log-spaced
$\alpha$ values from $10^{-3}$ to $10^{0.3}$
and $\ell_1$ ratios $\{0.1,0.5,0.9\}$.
Ridge regression \citep{hoerl1970ridge} selects
$\alpha$ from 12 log-spaced values between
$1$ and $10^4$ using efficient leave-one-out MSE.
Ties retain the first best candidate.
HGB uses fixed hyperparameters without early
stopping \citep{ke2017lightgbm,pedregosa2011sklearn}.
PCA ranks and neural hyperparameters were fixed,
except for the exploratory adversarial sensitivity
analysis (Appendix~\ref{app:adversarial_sensitivity}).

\noindent\textbf{Nested preprocessing.}
All fitted transformations and learners were
refitted within each inner stacking training split.
For elastic-net and ridge penalty selection,
preprocessing was fitted once to the enclosing
training partition rather than refitted within
each penalty-selection fold.
Outer-test patients never contributed to fitting.

A fully nested sensitivity analysis refitting
preprocessing within every penalty-selection fold
(using five-fold CV instead of leave-one-out for
ridge) yielded a Main4 gain of $\Delta R^2=0.014$
(95\% CI $[-0.002,0.029]$), compared with $0.012$
(95\% CI $[-0.003,0.028]$) in the primary analysis.

\subsection{Software and Computational Resources}
\label{app:software_resources}

Primary neural experiments used NVIDIA L4 GPUs, Python
3.10.19, PyTorch 2.10.0 (CUDA 12.8), NumPy 1.24.4,
pandas 2.0.3, and scikit-learn 1.6.1.
Conventional analyses used Python 3.13,
NumPy 2.2.6, pandas 2.3.3, scikit-learn 1.7.2,
SciPy 1.18.1, statsmodels 0.15, and
neuroCombat 0.2.12.

\noindent\textbf{Reproducibility.}
Conventional analyses are documented in two
notebooks (cohort construction and analysis),
with corresponding summary result tables.
Authorized PPMI users can regenerate the analytical
cohort, evaluation partitions, and prediction
exports using the notebooks and shared seeds.
Refitting on different processor architectures
changed repeated-CV gains by at most 0.0014 without
altering conclusions.

Random seeds were fixed as described in
Appendix~\ref{app:training_optimization}.
Deterministic PyTorch and CUDA/cuDNN algorithms
were not enforced; exact numerical reproducibility
across executions is therefore not guaranteed.

Neural experiments are documented through retained
source files, configuration files, per-fold model
checkpoints, and prediction exports, including
the additional preprocessing and robustness
controls.

\subsection{Evaluation and Statistical Procedures}
\label{app:statistical_procedures}

\noindent\textbf{Evaluation partitions and metrics.}
Five-fold patient-level partitions were generated
after locking the cohort ($n=1{,}158$), stratifying
jointly by cognitive-composite quartile and scanner
group, with seeds 2026--2028.
Identical stored partitions (231--232 test patients
per fold) were used across all comparative models.
Outer-test patients were excluded from all fitting
and model selection.

$R^2$, MAE, and RMSE were computed from pooled
out-of-fold predictions within each repeat and
averaged across repeats. 

\noindent\textbf{Corrected resampled tests.}
For each paired comparison, fold $j$ contributes
$d_j=5(\mathrm{SSE}_{j}^{\mathrm{ref}}-
\mathrm{SSE}_{j}^{\mathrm{model}})/\mathrm{SST}$,
whose mean across $J=15$ folds equals the
repeat-averaged pooled $\Delta R^2$. Here, $\mathrm{SSE}_j$ denotes the sum of squared
prediction errors within fold $j$, and
$\mathrm{SST}=\sum_{i=1}^{N}(y_i-\bar{y})^2$
denotes the total sum of squares across the
evaluated cohort.
The corrected resampled statistic is
\begin{equation}
t_{\mathrm{corr}}=
\frac{\overline{d}}
{\sqrt{(1/J+0.25)s_d^2}},
\label{eq:corrected_resampled_t}
\end{equation}
where $s_d^2$ is the sample variance of the fold
contributions and $0.25$ is the nominal test-to-training
sample-size ratio.
Two-sided inference uses a $t$ distribution with
14 degrees of freedom \citep{nadeau2003inference},
approximately accounting for overlapping training sets.

\noindent\textbf{Multiple comparisons.}
Holm correction was applied separately to:
(i) the five prespecified stacks against clinical-only
prediction within each preprocessing or control
setting (demographic residualization, ComBat, CovBat,
scanner adjustment, Siemens~3T only, and exclusion
of cumulative-log predictors);
(ii) the two scanner-label controls; and
(iii) 14 neural comparisons (five configurations
against clinical-only and Main4, and four against
standard gated fusion).
Single-source stacks, early fusion, LOSO, and temporal
holdout were exploratory
and reported with confidence intervals only.

\noindent\textbf{Bootstrap uncertainty.}
Each of 2,000 patient-level bootstrap resamples
(seed 7) uses the same participant draw for both
compared models and all three repeats.
The repeat-averaged pooled $\Delta R^2$ is recomputed
for each resample.
We report nominal 95\% percentile intervals and
two-sided bootstrap $p$-values,
$2\min\{\Pr(\Delta R^{2*}\leq0),
\Pr(\Delta R^{2*}\geq0)\}$,
bounded below by $1/2000$.
Intervals quantify patient sampling variability
conditional on fitted models, excluding refitting
variability \citep{bates2024cv}.
LOSO resampling is stratified by acquisition group
(Appendix~\ref{app:loso_protocol}).

\section{Extended Scanner-Confounding Analyses}
\label{app:scanner}

\subsection{Scanner Characteristics and Batch Definition}
\label{app:scanner_groups}

Scanner groups were defined from manufacturer family
(Siemens, GE, Philips, or other) and field strength,
using a threshold of 2.5\,T to distinguish nominal
3\,T and 1.5\,T bins. The latter includes three
GE 0.7\,T acquisitions. Manufacturer names were
mapped by prefix. Groups with fewer than 40
participants after enrollment filtering were pooled
into OTHER, comprising Philips 1.5\,T (36),
Toshiba 1.5\,T (8), and unknown-manufacturer
1.5\,T (4) acquisitions.
Manufacturer and field strength were available
for all retained scans, although four manufacturer
codes were uninformative.
Group definitions used neither acquisition-site
identifiers nor cognitive outcomes.
Group sizes appear in Table~\ref{tab:cohort_scanner}.

\subsection{Assessment of Scanner-Associated Information}
\label{app:scanner_probes}

\noindent\textbf{Original MRI representations.}
Scanner predictability was evaluated using
$\ell_2$-regularized multinomial logistic regression
($C=1$, L-BFGS, maximum 3,000 iterations,
no class weighting) and histogram gradient-boosting
classification (balanced class weights, 200 iterations,
learning rate 0.05, maximum depth 3).
Neither probe was tuned.
Both used the first repeat of the stored five-fold
partition. Median imputation, standardization,
PCA (at most 64 components), and harmonization
were fitted exclusively on training patients.
Harmonized inputs additionally underwent demographic
residualization; the matched-preprocessing control
is described in Appendix~\ref{app:combat}.

\noindent\textbf{Learned neural representations.}
Independent linear probes were fitted separately
within each outer fold using frozen neural checkpoints.
Inputs comprised concatenated imaging latents
(96-D), fused representations (32-D), and original
clinical features (210-D).
Each probe used median imputation, standardization,
and $\ell_2$-regularized logistic regression
(default $C$, maximum 3,000 iterations,
no class weighting).
Probes were fitted on the entire outer-training
partition, including optimization and internal
validation patients, and evaluated on outer-test
patients. Neural input preprocessing and PCA
remained restricted to the optimization subset.
OOF predictions were pooled across folds and repeats,
without pooling latents from independently trained
models.

Scanner classification metrics were accuracy,
balanced accuracy, and macro-$F_1$.
Majority-class accuracy and macro-$F_1$ references
were $0.618$ and $0.127$, respectively;
chance balanced accuracy was $1/6$.
Scanner predictability measures information accessible
to the specified probe, not necessarily information
exploited by the cognitive prediction model.

\subsection{Detailed Scanner-Probe Results}
\label{app:neural_probe_results}

Figure~\ref{fig:primary_oof}(b) summarizes scanner
predictability of learned imaging and fused
representations. The original 210-dimensional clinical features
yielded accuracy $0.547$, balanced accuracy $0.349$,
and macro-$F_1$ $0.351$.
Although explicit acquisition identifiers were
excluded (Appendix~\ref{app:clinical_features}),
clinical variables may indirectly capture
acquisition-associated population and data-collection
differences.
These probe scores are independent of neural
configuration.

Adversarial configurations reduced fused scanner
predictability while increasing imaging scanner
predictability, providing no evidence of successful
scanner-invariant imaging representation learning.

\subsection{Modality Gating-Weight Analysis}
\label{app:gating_weights}

Mean clinical gating weights ($\pm$SD across
15 complete-input validation folds) were
$0.451\pm0.134$, $0.499\pm0.133$,
$0.494\pm0.136$, $0.848\pm0.071$, and
$0.956\pm0.018$ for gated, masking-only,
consistency, adversary, and full RAMF,
respectively. These statistics exclude the
duration-matched and short-GRL configurations.
Increased clinical weighting does not establish
reduced model reliance on MRI or explain
predictive performance degradation.

\subsection{Scanner-Associated Predictive Effects}
\label{app:scanner_controls}

\noindent\textbf{Scanner-label controls.}
Ordinary least-squares prediction using one-hot
scanner indicators achieved $R^2=0.033$.
Appending scanner indicators to clinical predictors
yielded $R^2=0.103$ ($\Delta R^2=0.013$,
95\% CI $[0.006,0.020]$).
Non-negative stacking of clinical and scanner-only
predictions using inner three-fold OOF predictions
yielded $R^2=0.106$ ($\Delta R^2=0.016$,
95\% CI $[0.003,0.030]$).
Both gains met the statistical support criterion.

\noindent\textbf{Scanner-adjusted MRI prediction.}
Scanner indicators were appended to clinical
predictors and included alongside demographics
in MRI residualization before standardization,
PCA, and ridge regression.
All stacks were refitted, with gains measured
relative to the scanner-adjusted clinical baseline.

Clinical/Main4 $R^2$ values were $0.090/0.103$
without harmonization, $0.090/0.089$ with ComBat
or CovBat, $0.103/0.104$ after scanner adjustment,
$0.053/0.039$ within Siemens~3T, and $0.055/0.016$
under pooled LOSO evaluation.
Main4 Holm-adjusted $p$-values (corrected $t$-test /
bootstrap) were $1.000/0.440$ without harmonization,
$1.000/1.000$ under ComBat, CovBat, and scanner
adjustment, and $1.000/0.556$ within Siemens~3T.
LOSO contrasts were exploratory.
Paired gains and confidence intervals appear in
Figure~\ref{fig:scanner_utility_loso}(a).

\noindent\textbf{Acquisition-site confounding.}
Site identifiers were not used as batch factors
or covariates. Scanner groups therefore represent
proxies for site, scanner, protocol, enrollment-era,
and population differences.
After adjustment for demographics, enrollment era,
and cross-fitted clinical predictions, scanner group
retained a partial $R^2$ of $0.025$
(nested $F$-test $p<0.001$; permutation $p=0.001$,
1,000 permutations with plus-one correction).
The association was driven mainly by OTHER
($-0.44$ composite units relative to Siemens~3T,
95\% CI $[-0.65,-0.23]$).
Technical acquisition effects and population
differences cannot be fully disentangled.

\subsection{ComBat Implementation and Harmonization}
\label{app:combat}

\noindent\textbf{ComBat.}
Harmonization used neuroCombat v0.2.12
\citep{fortin2018harmonization} with default parametric
empirical Bayes estimation, separately for each
of the seven MRI feature matrices.
Scanner group was the batch factor; age, age squared,
education, and categorical sex were protected
covariates. Cognitive outcomes were never included.

Features with standard deviation $\leq 10^{-6}$
within any training batch were removed in
harmonized arms. This primarily affected
MedicalNet (1,428--1,468 of 2,048 features retained
across first-repeat folds); at most five features
were removed from each other representation.
Stored training estimates were applied to held-out
patients from observed batches, using the average
training covariate effect.
Held-out values were clipped to the training range
extended by three standard deviations before
demographic residualization.
Using patient-specific covariate effects yielded
similar Main4 gains ($\Delta R^2=-0.001$,
95\% CI $[-0.013,0.010]$).

Harmonization preceded demographic residualization
and subsequent preprocessing
(Appendix~\ref{app:feature_preprocessing}).
All fitted steps were refitted within inner stacking
folds. ComBat was omitted from LOSO because the
held-out batch was absent during training, and
was not applied in default neural fusion.

\noindent\textbf{CovBat.}
CovBat \citep{chen2022covbat} additionally harmonized
principal-component scores explaining 95\% of
standardized ComBat residual variance using a
second ComBat step without covariates.
Features were reconstructed on the original scale
using stored covariate effects.
Held-out patients were projected onto training
components and adjusted using stored parameters.
Retained component counts ranged from 27 (FD)
to 180 (MedGemma) across first-repeat folds.
DeepComBat \citep{hu2024deepcombat} was not evaluated
because of limited training samples in smaller
scanner groups.

\noindent\textbf{Matched-preprocessing control.}
To isolate harmonization effects, the matched
scanner-probe control applied the same within-batch
feature filtering, held-out clipping, and demographic
residualization without ComBat or CovBat.
The same subsequent imputation, standardization,
PCA, and probe procedures were used.
Balanced accuracy changed by at most $0.024$
relative to unharmonized inputs, substantially less
than the reductions following harmonization
(Figure~\ref{fig:scanner_probe_summary}).

\subsection{Within-Scanner Sensitivity Analysis}
\label{app:within_scanner}

All conventional learners and stacks were retrained
and evaluated within the Siemens~3T subgroup
($n=716$), retaining the original repeated fold
assignments and nested model selection.
This restriction reduces manufacturer and
field-strength heterogeneity but does not eliminate
site, scanner-model, protocol, or population
differences.
Results appear in
Figure~\ref{fig:scanner_utility_loso}(a).

\subsection{Enrollment-Era and Temporal Analyses}
\label{app:temporal_scanner}

Enrollment year was modeled using linear and
quadratic terms centered at 2015.
Year-only prediction achieved $R^2=0.002$,
and adding these terms to clinical predictors
changed $R^2$ by less than $0.001$.

For temporal holdout, participants were ordered
by enrollment month (stable ordering for ties;
median date imputation for three missing dates).
Models were trained on the earliest 810 participants
and evaluated on the 348 most recent enrollees
(December 2022 onward).
The clinical model achieved $R^2=0.063$.
Main4 gains were $\Delta R^2=0.011$
(95\% CI $[-0.020,0.041]$) without harmonization
and $-0.004$ (95\% CI $[-0.035,0.025]$)
with training-fitted ComBat.
No prespecified stack yielded a gain with a
confidence interval excluding zero.

These findings do not exclude more complex
temporal or site-associated confounding.

\subsection{Cross-Scanner Evaluation and Aggregation}
\label{app:loso_protocol}

For each held-out scanner group $k$, LOSO partitions
were defined as
\begin{equation}
\begin{aligned}
\mathcal{D}_{\mathrm{train}}^{(-k)}
&=\{(\mathbf{x}_i,y_i):s_i\neq k\},\\
\mathcal{D}_{\mathrm{test}}^{(k)}
&=\{(\mathbf{x}_i,y_i):s_i=k\}.
\end{aligned}
\label{eq:scanner_holdout}
\end{equation}
All preprocessing, model fitting, selection, and
inner three-fold stacking excluded the held-out
group. ComBat was omitted because the test batch
was absent during training.

For group-specific performance $R_k^2$ and group
size $n_k$, three aggregation strategies were used:
\begin{align}
\overline{R^2}_{\mathrm{group}}
&=\frac{1}{K}\sum_{k=1}^{K}R_k^2,
\label{eq:loso_unweighted}\\
\overline{R^2}_{\mathrm{weighted}}
&=\frac{\sum_{k=1}^{K}n_kR_k^2}
{\sum_{k=1}^{K}n_k},
\label{eq:loso_weighted}\\
R^2_{\mathrm{pooled}}
&=1-
\frac{\sum_{i=1}^{N}(y_i-\widehat{y}_i)^2}
{\sum_{i=1}^{N}(y_i-\overline{y})^2}.
\label{eq:loso_pooled}
\end{align}
Here, $K=6$, $N=1{,}158$, and each prediction
comes from a model trained without the participant's
scanner group. These aggregation strategies are
not equivalent.

LOSO uncertainty was estimated using 2,000
patient-level bootstrap resamples stratified by
acquisition group, drawing $n_k$ patients with
replacement within each group and recomputing
paired gains and all three aggregates.
Percentile 95\% intervals used seed~3 for the
main LOSO export and seed~7 for paired late-fusion
contrasts. These intervals are conditional on
the six observed acquisition groups rather than
a broader population of unseen scanners.

The main-paper comparison reports pooled
$\Delta R^2$ relative to Main4
(Figure~\ref{fig:scanner_utility_loso}(b)).
Group-specific and unweighted mean $R^2$
appear in Appendix~\ref{app:loso_results}.

\section{Additional Predictive Performance Results}
\label{app:prediction}

\begin{table}[htbp]
\centering
\footnotesize
\caption{\textbf{Primary out-of-fold prediction performance.}
Metrics averaged across three repeats of five-fold
patient-level CV ($n=1{,}158$).}
\label{tab:primary_oof_extended}
\begin{tabular}{@{}lrrr@{}}
\toprule
\textbf{Model} &
\textbf{$R^2$} &
\textbf{MAE} &
\textbf{RMSE} \\
\midrule
Clinical          &  0.090 & 0.476 & 0.612 \\
Early fusion      &  0.037 & 0.478 & 0.629 \\
Main4             &  0.103 & 0.476 & 0.608 \\
Anatomy stack     &  0.095 & 0.477 & 0.610 \\
Neuro-JEPA stack  &  0.095 & 0.475 & 0.610 \\
\midrule
Gated             &  0.089 & 0.477 & 0.612 \\
Masking only      &  0.085 & 0.477 & 0.614 \\
Consistency       &  0.085 & 0.477 & 0.614 \\
Adversary         & -0.144 & 0.535 & 0.686 \\
Full RAMF         & -0.157 & 0.541 & 0.690 \\
\bottomrule
\end{tabular}
\end{table}

\subsection{Extended Baseline Comparisons}
\label{app:extended_baselines}

The unharmonized all-source stack achieved
$R^2=0.101$. Prespecified stacking comparisons
are reported in Table~\ref{tab:prespecified_families}.

Early fusion was sensitive to an extreme MedicalNet
embedding: one held-out participant received a
prediction of $-9.9$ (observed composite $-0.65$),
reducing that repeat's $R^2$ to $-0.090$
(other repeats: $0.102$ and $0.100$).
Clipping predictions to the training outcome range,
as in the individual MRI learners, yielded
$R^2=0.093$.

\begin{table}[htbp]
\centering
\scriptsize
\caption{\textbf{Prespecified late-fusion comparisons against the clinical-only model in each setting.}
Estimand, intervals, and tests follow
Appendix~\ref{app:statistical_procedures}; Holm adjustment within the five stacks of each setting.
No comparison satisfied the supported criterion.}
\label{tab:prespecified_families}
\begin{tabular}{@{}lccccc@{}}
\toprule
\textbf{Stack} & \textbf{$\Delta R^2$} & \textbf{95\% CI} & \textbf{Folds$+$} & \textbf{Holm $p_t$} & \textbf{Holm $p_{\mathrm{boot}}$} \\
\midrule
\multicolumn{6}{@{}l}{\textit{Demographic residualization}} \\
\quad Clinical + SynthSeg & 0.005 & [$-$0.005, 0.015] & 11/15 & 1.000 & 0.906 \\
\quad Clinical + FD & $-$0.003 & [$-$0.006, 0.000] & 4/15 & 1.000 & 0.415 \\
\quad Clinical + anatomy & 0.005 & [$-$0.005, 0.015] & 11/15 & 1.000 & 0.906 \\
\quad Main4 & 0.012 & [$-$0.003, 0.028] & 11/15 & 1.000 & 0.440 \\
\quad All-source stack & 0.011 & [$-$0.012, 0.035] & 12/15 & 1.000 & 0.906 \\
\midrule
\multicolumn{6}{@{}l}{\textit{Fold-wise ComBat}} \\
\quad Clinical + SynthSeg & 0.001 & [$-$0.008, 0.010] & 11/15 & 1.000 & 1.000 \\
\quad Clinical + FD & $-$0.004 & [$-$0.007, $-$0.001] & 3/15 & 0.985 & 0.105 \\
\quad Clinical + anatomy & 0.001 & [$-$0.008, 0.010] & 10/15 & 1.000 & 1.000 \\
\quad Main4 & $-$0.001 & [$-$0.014, 0.011] & 7/15 & 1.000 & 1.000 \\
\quad All-source stack & 0.001 & [$-$0.019, 0.021] & 8/15 & 1.000 & 1.000 \\
\midrule
\multicolumn{6}{@{}l}{\textit{Fold-wise CovBat}} \\
\quad Clinical + SynthSeg & 0.000 & [$-$0.008, 0.010] & 10/15 & 1.000 & 1.000 \\
\quad Clinical + FD & $-$0.004 & [$-$0.007, $-$0.001] & 4/15 & 1.000 & 0.070 \\
\quad Clinical + anatomy & 0.000 & [$-$0.009, 0.009] & 9/15 & 1.000 & 1.000 \\
\quad Main4 & $-$0.001 & [$-$0.013, 0.011] & 8/15 & 1.000 & 1.000 \\
\quad All-source stack & 0.001 & [$-$0.017, 0.019] & 7/15 & 1.000 & 1.000 \\
\midrule
\multicolumn{6}{@{}l}{\textit{ComBat, exact held-out covariates}} \\
\quad Clinical + SynthSeg & 0.001 & [$-$0.007, 0.010] & 11/15 & 1.000 & 1.000 \\
\quad Clinical + FD & $-$0.004 & [$-$0.007, $-$0.001] & 3/15 & 1.000 & 0.065 \\
\quad Clinical + anatomy & 0.001 & [$-$0.007, 0.009] & 10/15 & 1.000 & 1.000 \\
\quad Main4 & $-$0.001 & [$-$0.013, 0.010] & 8/15 & 1.000 & 1.000 \\
\quad All-source stack & 0.001 & [$-$0.016, 0.019] & 6/15 & 1.000 & 1.000 \\
\midrule
\multicolumn{6}{@{}l}{\textit{Scanner-adjusted}} \\
\quad Clinical + SynthSeg & 0.000 & [$-$0.008, 0.009] & 8/15 & 1.000 & 1.000 \\
\quad Clinical + FD & $-$0.003 & [$-$0.005, $-$0.000] & 5/15 & 1.000 & 0.145 \\
\quad Clinical + anatomy & 0.000 & [$-$0.008, 0.009] & 8/15 & 1.000 & 1.000 \\
\quad Main4 & 0.001 & [$-$0.010, 0.012] & 9/15 & 1.000 & 1.000 \\
\quad All-source stack & 0.001 & [$-$0.015, 0.017] & 8/15 & 1.000 & 1.000 \\
\midrule
\multicolumn{6}{@{}l}{\textit{Siemens 3T only ($n=716$)}} \\
\quad Clinical + SynthSeg & $-$0.006 & [$-$0.015, 0.003] & 5/15 & 1.000 & 0.556 \\
\quad Clinical + FD & $-$0.003 & [$-$0.010, 0.005] & 6/15 & 1.000 & 0.556 \\
\quad Clinical + anatomy & $-$0.006 & [$-$0.015, 0.003] & 5/15 & 1.000 & 0.556 \\
\quad Main4 & $-$0.014 & [$-$0.035, 0.004] & 6/15 & 1.000 & 0.556 \\
\quad All-source stack & $-$0.017 & [$-$0.037, 0.001] & 4/15 & 1.000 & 0.315 \\
\midrule
\multicolumn{6}{@{}l}{\textit{Without the 34 cumulative-log predictors}} \\
\quad Clinical + SynthSeg & 0.005 & [$-$0.004, 0.015] & 11/15 & 1.000 & 0.807 \\
\quad Clinical + FD & $-$0.002 & [$-$0.006, 0.001] & 4/15 & 1.000 & 0.632 \\
\quad Clinical + anatomy & 0.005 & [$-$0.005, 0.016] & 11/15 & 1.000 & 0.807 \\
\quad Main4 & 0.012 & [$-$0.003, 0.028] & 10/15 & 1.000 & 0.540 \\
\quad All-source stack & 0.011 & [$-$0.011, 0.035] & 12/15 & 1.000 & 0.807 \\
\bottomrule
\end{tabular}
\end{table}

\subsection{Encoder-Selection Sensitivity}
\label{app:encoder_sensitivity}

Two alternative gated configurations retained the
64-dimensional embedding input and identical
architecture, optimization, and evaluation protocols.
The all-five-encoder configuration standardized
each embedding source separately before concatenation
and joint PCA to 64 components.
PCA was fitted on the optimization subset only.
The second configuration replaced MedicalNet with
BrainIAC, retaining Neuro-JEPA. These encoders had
the lowest linear scanner predictability among
the five encoders
(Figure~\ref{fig:scanner_probe_summary}).
Selection was based on the aggregate scanner audit
rather than nested within outer training folds.

The original gated, all-five-encoder, and
BrainIAC--Neuro-JEPA configurations achieved
$R^2=0.089$, $0.085$, and $0.070$, respectively.
Relative to original gated fusion, paired gains
were $-0.0042$ (95\% CI $[-0.0182,0.0097]$)
and $-0.0193$ (95\% CI $[-0.0342,-0.0045]$),
respectively. The latter nominal difference did
not survive Holm correction across six exploratory
comparisons.

Lower encoder scanner predictability therefore
did not translate into improved cognitive prediction.
Differences in encoder architecture, pretraining,
preprocessing, and PCA configuration prevent
attributing performance differences exclusively
to scanner dependence.
Only standard gated fusion was evaluated with
these alternative encoder configurations.

\subsection{Paired Statistical Comparisons}
\label{app:paired_comparisons}

Gated, masking-only, and consistency-regularized
fusion showed no statistically supported advantage
over clinical-only or Main4 prediction.
Both adversarial configurations exhibited supported
performance degradation relative to these baselines
(Table~\ref{tab:c03_ramf}).

Relative to standard gated fusion, adversary and
full RAMF yielded $\Delta R^2 = -0.233$
(95\% CI [$-0.287$, $-0.185$]) and $-0.246$
(95\% CI [$-0.298$, $-0.197$]), respectively.
Both degradations met the statistical support
criterion.

\begin{table}[htbp]
\centering
\scriptsize
\caption{\textbf{Paired neural fusion comparisons (separate Holm family of 14 comparisons).}
$\Delta R^2$ on the shared MRI-matched cohort ($n=1{,}158$); estimand, intervals, and tests follow
Appendix~\ref{app:statistical_procedures}.
Folds$+$ counts the 15 fold contributions with a gain.}
\label{tab:c03_ramf}
\begin{tabular}{@{}lccccc@{}}
\toprule
\textbf{Model} & \textbf{$\Delta R^2$} & \textbf{95\% CI} & \textbf{Folds$+$} & \textbf{Holm $p$ ($t$ / boot)} & \textbf{Verdict} \\
\midrule
\multicolumn{6}{@{}l}{\textit{Reference: Clinical}} \\
\quad Gated & $-$0.001 & [$-$0.026, 0.024] & 7/15 & 1.000 / 1.000 & Descriptive \\
\quad Masking only & $-$0.005 & [$-$0.028, 0.018] & 6/15 & 1.000 / 1.000 & Descriptive \\
\quad Consistency & $-$0.005 & [$-$0.027, 0.018] & 6/15 & 1.000 / 1.000 & Descriptive \\
\quad Adversary & $-$0.234 & [$-$0.291, $-$0.178] & 0/15 & 0.018 / 0.007 & Supported \\
\quad Full RAMF & $-$0.247 & [$-$0.303, $-$0.194] & 0/15 & 0.003 / 0.007 & Supported \\
\midrule
\multicolumn{6}{@{}l}{\textit{Reference: Main4}} \\
\quad Gated & $-$0.013 & [$-$0.037, 0.012] & 5/15 & 1.000 / 1.000 & Descriptive \\
\quad Masking only & $-$0.017 & [$-$0.042, 0.007] & 5/15 & 1.000 / 1.000 & Descriptive \\
\quad Consistency & $-$0.017 & [$-$0.041, 0.006] & 5/15 & 1.000 / 1.000 & Descriptive \\
\quad Adversary & $-$0.246 & [$-$0.305, $-$0.192] & 0/15 & 0.018 / 0.007 & Supported \\
\quad Full RAMF & $-$0.259 & [$-$0.315, $-$0.206] & 0/15 & 0.004 / 0.007 & Supported \\
\midrule
\multicolumn{6}{@{}l}{\textit{Reference: Gated}} \\
\quad Masking only & $-$0.004 & [$-$0.015, 0.007] & 7/15 & 1.000 / 1.000 & Descriptive \\
\quad Consistency & $-$0.004 & [$-$0.015, 0.007] & 7/15 & 1.000 / 1.000 & Descriptive \\
\quad Adversary & $-$0.233 & [$-$0.287, $-$0.185] & 0/15 & 0.012 / 0.007 & Supported \\
\quad Full RAMF & $-$0.246 & [$-$0.298, $-$0.197] & 0/15 & 0.003 / 0.007 & Supported \\
\bottomrule
\end{tabular}
\end{table}

\subsection{Checkpoint Selection and Representation Diagnostics}
\label{app:checkpoint_diagnostics}

Independent scanner probes reused frozen checkpoints
from the minimum-epoch-10 and minimum-epoch-50
non-adversarial controls, following
Appendix~\ref{app:scanner_probes}.
Clinical gating weights were
$0.633\pm0.104$ and $0.645\pm0.061$, respectively
(mean $\pm$ SD across 15 internal validation folds).

Relative to standard gated fusion, the minimum-epoch-50
control numerically reproduced approximately $77\%$
of the adversarial cognitive performance gap,
$64\%$ of the reduction in fused scanner balanced
accuracy, and $49\%$ of the increase in clinical
gating weight (Table~\ref{tab:duration_lambda}).
These descriptive comparisons do not constitute
a causal decomposition.

Reduced fused scanner predictability and increased
clinical gating weights are therefore not unique
signatures of adversarial learning.
Model reliance on MRI is separately assessed in
Appendix~\ref{app:mri_removal_sensitivity}.

\subsection{Neural Harmonization Sensitivity}
\label{app:neural_harmonization}

Standard gated fusion was retrained with demographic
residualization alone or ComBat followed by
residualization, using the preprocessing protocol
in Appendix~\ref{app:feature_preprocessing}.
Architecture, evaluation partitions, optimization,
and checkpoint selection remained unchanged.

\begin{table}[htbp]
\centering
\footnotesize
\caption{\textbf{Neural preprocessing sensitivity.}
BA denotes linear scanner-probe balanced accuracy.
Clinical gate denotes the mean test-set clinical
gating weight across 15 folds.}
\label{tab:neural_harmonization}
\begin{tabular}{@{}lrrrrrr@{}}
\toprule
& & & &
\multicolumn{2}{c}{Scanner BA} & \\
\cmidrule(lr){5-6}
\textbf{Preprocessing} &
$\boldsymbol{R^2}$ &
\textbf{MAE} &
\textbf{RMSE} &
\textbf{Imaging} &
\textbf{Fused} &
\textbf{Clin. gate} \\
\midrule
Default
 & 0.089 & 0.477 & 0.612 & 0.631 & 0.566 & 0.447 \\
Residualization
 & 0.084 & 0.479 & 0.614 & 0.660 & 0.575 & 0.456 \\
ComBat + residual.
 & 0.057 & 0.484 & 0.623 & 0.235 & 0.190 & 0.537 \\
\bottomrule
\end{tabular}
\end{table}

\begin{table}[htbp]
\centering
\footnotesize
\caption{\textbf{Paired neural preprocessing comparisons.}
Nominal 95\% patient-bootstrap confidence intervals
($B=2{,}000$, seed~7). Comparisons are exploratory
and unadjusted for multiple testing.}
\label{tab:neural_harmonization_paired}
\begin{tabular}{@{}lrr@{}}
\toprule
\textbf{Comparison} &
$\boldsymbol{\Delta R^2}$ &
\textbf{95\% CI} \\
\midrule
Residualization $-$ Gated
 & -0.0057 & $[-0.0172,0.0062]$ \\
Residualization $-$ Clinical
 & -0.0065 & $[-0.0303,0.0189]$ \\
Residualization $-$ ComBat
 & 0.0266 & $[0.0132,0.0401]$ \\
ComBat $-$ Gated
 & -0.0323 & $[-0.0488,-0.0157]$ \\
ComBat $-$ Clinical
 & -0.0331 & $[-0.0562,-0.0087]$ \\
ComBat $-$ ComBat Main4
 & -0.0321 & $[-0.0552,-0.0070]$ \\
\bottomrule
\end{tabular}

\smallskip
{\footnotesize ComBat denotes the neural configuration
with ComBat followed by demographic residualization.}
\end{table}

Tables~\ref{tab:neural_harmonization}
and~\ref{tab:neural_harmonization_paired}
summarize these exploratory results.
Residualization alone produced an uncertain change
in cognitive prediction. The additional ComBat
pipeline reduced cognitive performance and linear
scanner predictability in both imaging and fused
representations.
Because this pipeline also includes feature filtering
and clipping, the performance reduction cannot be
attributed exclusively to ComBat harmonization.

\section{Additional Robustness and Ablation Experiments}
\label{app:robustness}

\subsection{Robustness Evaluation Protocols}
\label{app:robustness_protocols}

The five neural configurations used shared architecture,
preprocessing, and evaluation partitions: standard gated (no additional training objectives), masking-only, masking with
consistency, adversary-only, and full RAMF
(masking, consistency, and adversary).
Training and checkpoint-selection protocols are
described in Appendix~\ref{app:training_optimization}.

Retrained ablations and frozen-checkpoint inference
evaluated removal of FD, foundation-model embeddings,
SynthSeg volumes, or all MRI blocks, retaining the
clinical block throughout.
Retrained ablations optimized models under fixed
availability masks, whereas test-time removal modified
the masks without updating model parameters.
Missing-representation robustness is distinct from
acquisition-group generalization
(Appendix~\ref{app:loso_protocol}).

\subsection{Per-Scanner-Group Generalization Results}
\label{app:loso_results}

Table~\ref{tab:loso_group_r2} reports group-specific
and unweighted mean LOSO performance under the
primary/default training schedules.
Pooled paired gains relative to Main4 appear in
Figure~\ref{fig:scanner_utility_loso}(b).

\begin{table}[htbp]
\centering
\footnotesize
\caption{\textbf{Group-specific LOSO $R^2$.}
Mean denotes the unweighted average across six
held-out acquisition groups.}
\label{tab:loso_group_r2}
\begin{tabular}{@{}lrrrrrrr@{}}
\toprule
\textbf{Model} &
\textbf{S3T} &
\textbf{G3T} &
\textbf{S1.5T} &
\textbf{P3T} &
\textbf{G1.5T} &
\textbf{Other} &
\textbf{Mean} \\
\midrule
$n$ & 716 & 130 & 101 & 97 & 66 & 48 & -- \\
\midrule
Clinical
 & 0.039 & -0.014 & 0.109 & 0.011 & 0.065 & -0.243 & -0.005 \\
Main4
 & -0.035 & -0.045 & 0.135 & 0.057 & -0.055 & -0.134 & -0.013 \\
Gated
 & 0.006 & -0.042 & 0.023 & 0.118 & 0.124 & -0.243 & -0.002 \\
Masking
 & 0.002 & 0.003 & 0.032 & 0.127 & 0.135 & -0.332 & -0.005 \\
Consistency
 & 0.002 & 0.003 & 0.036 & 0.127 & 0.136 & -0.330 & -0.004 \\
Adversary
 & -0.233 & -0.296 & -0.222 & -0.517 & -0.029 & -0.634 & -0.322 \\
Full RAMF
 & -0.192 & -0.294 & -0.150 & -0.395 & -0.129 & -0.559 & -0.286 \\
\bottomrule
\end{tabular}

\smallskip
{\footnotesize S: Siemens; G: GE; P: Philips.
Other comprises heterogeneous acquisition groups.}
\end{table}

Gated, masking-only, and consistency fusion
outperformed Main4 descriptively in four of six
groups, but unweighted, patient-weighted, and pooled
confidence intervals all included zero.
Adversary and full RAMF exhibited negative gains
with intervals excluding zero under all three
aggregation strategies.

Bootstrap intervals are conditional on the observed
acquisition groups
(Appendix~\ref{app:loso_protocol}).

\subsection{Retrained Representation Ablations}
\label{app:retrained_ablations}

Relative to complete-input gated fusion ($R^2=0.089$),
retraining without FD, SynthSeg, or foundation-model
embeddings yielded $R^2=0.092$, $0.081$, and $0.066$,
respectively. Retraining with clinical features alone
yielded $R^2=0.057$, below the dedicated conventional
clinical baseline ($R^2=0.090$).
Embedding removal produced the largest observed
single-block deterioration.
These comparisons are descriptive because paired
uncertainty estimates were unavailable.

\subsection{Test-Time Missing-Representation Results}
\label{app:test_time_missing_results}

Table~\ref{tab:test_time_missing} reports performance
under frozen-checkpoint inference with different
representation availability masks.
For the MRI-removal analyses, $R^2$ was computed
by pooling out-of-fold predictions across all three
repeats. With identical participants and observed
outcomes in each repeat, this aggregation is
mathematically equivalent to the repeat-averaged
pooled $R^2$ defined in Appendix~\ref{app:statistical_procedures}.
We verified this equivalence numerically to machine
precision across all evaluated configurations.

\begin{table}[htbp]
\centering
\footnotesize
\caption{\textbf{Test-time missing-representation
robustness.}
OOF $R^2$ without model retraining ($n=1{,}158$).
The dedicated clinical baseline achieves $R^2=0.090$.}
\label{tab:test_time_missing}
\begin{tabular}{@{}lrrrr@{}}
\toprule
\textbf{Available inputs} &
\textbf{Gated} &
\textbf{Masking} &
\textbf{Consistency} &
\textbf{Full RAMF} \\
\midrule
All
 & 0.089 & 0.085 & 0.085 & -0.157 \\
Without FD
 & 0.076 & 0.082 & 0.082 & -0.155 \\
Without embeddings
 & 0.063 & 0.071 & 0.071 & -0.149 \\
Without SynthSeg
 & 0.055 & 0.068 & 0.069 & -0.162 \\
Clinical only
 & -0.001 & 0.012 & 0.016 & -0.174 \\
\bottomrule
\end{tabular}
\end{table}

Masking-only gains relative to standard gated fusion
ranged from $0.006$ to $0.013$ under MRI removal.
Only SynthSeg removal yielded a nominal confidence
interval excluding zero ($\Delta R^2=0.013$,
95\% CI $[0.0005,0.025]$).
Consistency regularization provided no additional
gain with a confidence interval excluding zero.
These exploratory intervals were unadjusted for
multiple comparisons.

Full RAMF remained negative under every mask.
Individual-block removal results for adversarial
gated fusion were unavailable; its all-MRI removal
results appear in
Appendix~\ref{app:mri_removal_sensitivity}.

\subsection{Prediction Sensitivity to MRI Removal}
\label{app:mri_removal_sensitivity}

All MRI blocks were removed at inference using
frozen checkpoints, retaining the clinical block.
Prediction sensitivity to MRI removal was quantified
as the mean absolute prediction change:
\begin{equation}
D_{\mathrm{MRI}}=
\frac{1}{RN}
\sum_{r=1}^{R}
\sum_{i=1}^{N}
\left|
\widehat{y}_{ir}^{\mathrm{full}}-
\widehat{y}_{ir}^{\mathrm{noMRI}}
\right|,
\label{eq:mri_sensitivity}
\end{equation}
where $R=3$ repeats and $N=1{,}158$ participants.

\begin{table}[htbp]
\centering
\footnotesize
\caption{\textbf{Prediction sensitivity to MRI removal.}
$\Delta R^2$ denotes MRI-removed minus complete-input
$R^2$, computed from unrounded metrics.
$D_{\mathrm{MRI}}$ is expressed in cognitive
composite units.}
\label{tab:mri_removal_sensitivity}
\begin{tabular}{@{}lrrrr@{}}
\toprule
\textbf{Configuration} &
\textbf{Full $R^2$} &
\textbf{No MRI $R^2$} &
\textbf{$\Delta R^2$} &
\textbf{$D_{\mathrm{MRI}}$} \\
\midrule
Gated
 & 0.089 & -0.001 & -0.090 & 0.141 \\
Gated + residualization
 & 0.084 & 0.013 & -0.071 & 0.124 \\
Gated + ComBat + residual.
 & 0.057 & 0.002 & -0.055 & 0.106 \\
Gated min10
 & -0.047 & -0.205 & -0.159 & 0.147 \\
Gated min50
 & -0.090 & -0.296 & -0.206 & 0.154 \\
Adversary
 & -0.144 & -0.207 & -0.064 & 0.058 \\
Full RAMF
 & -0.157 & -0.174 & -0.018 & 0.016 \\
\bottomrule
\end{tabular}
\end{table}

As shown in Table~\ref{tab:mri_removal_sensitivity},
relative to standard gated fusion, residualization
alone and ComBat followed by residualization reduced
MRI-removal sensitivity by approximately 12\%
and 25\%, respectively.
Checkpoint-selection constraints instead increased
MRI-removal sensitivity despite higher clinical
gating weights and lower fused scanner predictability.
Adversary and full RAMF exhibited reductions of
approximately 59\% and 89\%, respectively.
Thus, reduced fused scanner predictability can
accompany substantially different changes in
model reliance on MRI.

Inference-time removal may induce distribution
shift, particularly in models trained with complete
inputs. Thus, $D_{\mathrm{MRI}}$ measures prediction
sensitivity under the specified masking intervention,
not causal modality importance.
These comparisons are descriptive and do not
establish statistically significant differences.

\end{document}